\documentclass[runningheads]{llncs}
\usepackage[T1]{fontenc}
\usepackage{graphicx}
\usepackage{subcaption}
\usepackage{caption}
\usepackage{multirow}
\usepackage{booktabs}
\usepackage{dsfont}
\usepackage{amssymb}
\usepackage{amsmath}
\usepackage{url}
\usepackage{cite}
\usepackage[pagebackref=false,breaklinks=true,letterpaper=true,colorlinks,bookmarks=false]{hyperref}
\usepackage{color}

\begin{document}
\title{Efficient Post-hoc Calibration in Object Detection without Held-Out Data}
\titlerunning{Post-hoc Calibration in Object Detection without Held-Out Data}
%
\author{Nikolas Ebert\inst{1,2}
\and
Didier Stricker\inst{2} 
\and
Oliver Wasenmüller\inst{1}}
\authorrunning{N. Ebert et al.}
%

\institute{\textsuperscript{1}Mannheim University of Applied Sciences, Germany \\
\textsuperscript{2}University of Kaiserslautern-Landau (RPTU), Germany \\
\email{\{n.ebert,o.wasenmueller\}@th-mannheim.de}
\quad \email{didier.stricker@dfki.de}
}

\maketitle              
\begin{abstract}
Although deep neural networks have demonstrated strong performance in object detection, they often provide overconfident predictions, limiting their reliability in safety-critical scenarios. Confidence calibration is crucial for aligning predicted confidence with actual accuracy. While post-hoc calibration is common in classification, its application in object detection is limited, mainly due to the need for a separate held-out dataset, which is often unavailable in data-scarce scenarios. In this paper, we introduce a data-efficient post-hoc calibration method for object detectors that eliminates the need for a dedicated held-out calibration set. Our approach ultimately breaks with establish conventions and reuses training data for post-hoc calibrator optimization without being excluded from detector training. To counteract potential overfitting, we propose a stricter definition of true positives during calibration, effectively regularizing the confidence adjustment. This enables robust calibration without sacrificing training data or increasing model complexity. Extensive experiments demonstrate the strong performance of our method, outperforming both train-time and post-hoc calibration. For instance, on COCO, our approach reduces the D-ECE from 1.3 (with held-out calibration set) to just 0.4. These results highlight a simple, effective, and highly data-efficient solution for calibrating object detectors in real-world applications.

\end{abstract}
\section{Introduction}

\begin{figure}[t]
  \centering
    \begin{subfigure}{0.4\textwidth}
    \centering
    \includegraphics[width=\linewidth]{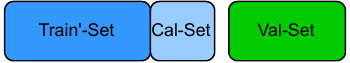}
    \caption{Cali-Set from Train-data}
    \label{fig:split_train}
  \end{subfigure}
  \hfill
  \begin{subfigure}{0.4\textwidth}
    \centering
    \includegraphics[width=\linewidth]{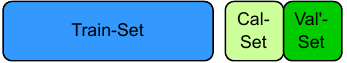}
    \caption{Cali-Set from Val-data}
    \label{fig:split_val}
  \end{subfigure}

  \vspace{3mm}

  \begin{subfigure}{0.4\textwidth}
    \centering
    \includegraphics[width=\linewidth]{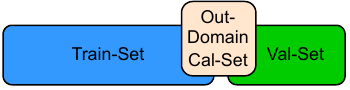}
    \caption{Cali-Set from OD-data}
    \label{fig:cal_od}
  \end{subfigure}
  \hfill
  \begin{subfigure}{0.4\textwidth}
    \centering
    \includegraphics[width=\linewidth]{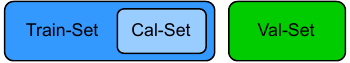}
    \caption{Ours}
    \label{fig:ours}
  \end{subfigure}
  \caption{Data subset allocation in post-hoc calibration for object detection. Conventional methods use a separate calibration set from (a) training or (b) validation data, reducing data for learning or evaluation. Others use (c) out-of-domain data, which risks poor calibration due to distribution shift. Our method (d) uses a subset of training data, achieving strong calibration without sacrificing training or validation performance.}
\end{figure}

Deep Neural Networks (DNNs) have enabled remarkable advancements in a wide range of computer vision tasks, including image classification \cite{touvron2021training,liu2021swin,he2016deep, ebert2023plg}, object detection \cite{Ren_2017,zhang2021varifocalnet, feng2021tood,zhang2022dino}, and semantic segmentation \cite{cordts2016cityscapes, liu2021swin}. As a result, they are increasingly being integrated into safety-critical applications such as autonomous driving \cite{cordts2016cityscapes,DiasDaCruz2020SVIRO} and medical imaging \cite{majchrowska2025assessing,BCCD2019,ebert2023transformer,ebert2025enhancing}. 
However, accuracy alone is insufficient in safety-critical applications, where models must also provide reliable and well-calibrated confidence estimates.
Yet, modern DNNs are frequently overconfident in their predictions, even when those predictions are wrong \cite{guo2017calibration}.
Ideally, the confidence expressed by a well-calibrated model should correspond directly to the likelihood of correctness.

While the calibration of neural networks for image classification \cite{guo2017calibration,tomani2022parameterized,jiang2018trust} has received considerable attention in recent years, object detection calibration remains comparatively underexplored \cite{kuppers2020multivariate,munir2023cal,kuzucu2024calibration}. 
Early approaches can be categorized as post-hoc calibration methods, which adjust the predicted confidence scores of a pre-trained model using a dedicated calibration set in order to reduce uncertainty. Typical parametric post-hoc techniques such as temperature scaling (TS) \cite{guo2017calibration} learn a global scaling factor to align predicted confidences with observed accuracy. 
Although post-hoc methods are simple and effective, they rely on held-out data, typically subsets of the training (Figure~\ref{fig:split_train}) or validation set (Figure~\ref{fig:split_val}), thereby reducing the data available for optimization or evaluation. This limitation is particularly problematic in data-scarce real-world scenarios such as medical imaging.
As an alternative, the calibration set used to train the post-hoc calibrator can be drawn from a different dataset (Figure \ref{fig:cal_od}) \cite{munir2023cal,munir2023bridging,munir2022towards,pathiraja2023multiclass}. For instance, models trained on COCO \cite{lin2014microsoft} or Cityscapes \cite{cordts2016cityscapes} are calibrated using subsets of Objects365 \cite{shao2019objects365} or BDD100K \cite{yu2020bdd100k}, respectively. However, this introduces a distribution shift, leading to degraded calibration performance.

Recently, train-time calibration approaches  \cite{munir2023cal,munir2023bridging,munir2022towards,pathiraja2023multiclass,liu2022devil,hebbalaguppe2022stitch} have gained attention by integrating calibration directly into the training process. These methods usually employ auxiliary losses that serve as regularization, improving the alignment between predicted confidence and accuracy.
Although these approaches have shown improved calibration performance, they are usually compared against TS, which is the sole post-hoc baseline. 
Moreover, despite their performance gains, train-time methods introduce additional complexity and hyperparameter to the training process.
In contrast, Kuzucu et al. \cite{kuzucu2024calibration} showed that carefully designed post-hoc methods can outperform train-time approaches in both simplicity and effectiveness. Nonetheless, the reliance on a dedicated calibration set (Figure \ref{fig:split_val}--\ref{fig:cal_od}) remains the main bottleneck, particularly in low-data scenarios.

In this paper, we address this limitation by introducing a simple yet data-efficient post-hoc solution that avoids the need for a dedicated calibration set. Unlike prior work, we break with the established convention \cite{guo2017calibration,kuzucu2024calibration} by calibrating directly on training data without excluding it from model learning (Figure \ref{fig:ours}). Despite its simplicity, our approach systematically mitigates overconfidence, aligns predicted confidence with empirical precision, and improves calibration metrics across benchmarks.
Furthermore, we provide new insights into the role of IoU thresholds in calibration: increasing the threshold during calibrator training acts as a regularizer, counteracting bias from reusing training data. This combination of methodological simplicity and principled analysis offers practical and reliable guidance for real-world object detection scenarios.

\begin{figure*}[t]
\centering
\includegraphics[width=.99\linewidth]{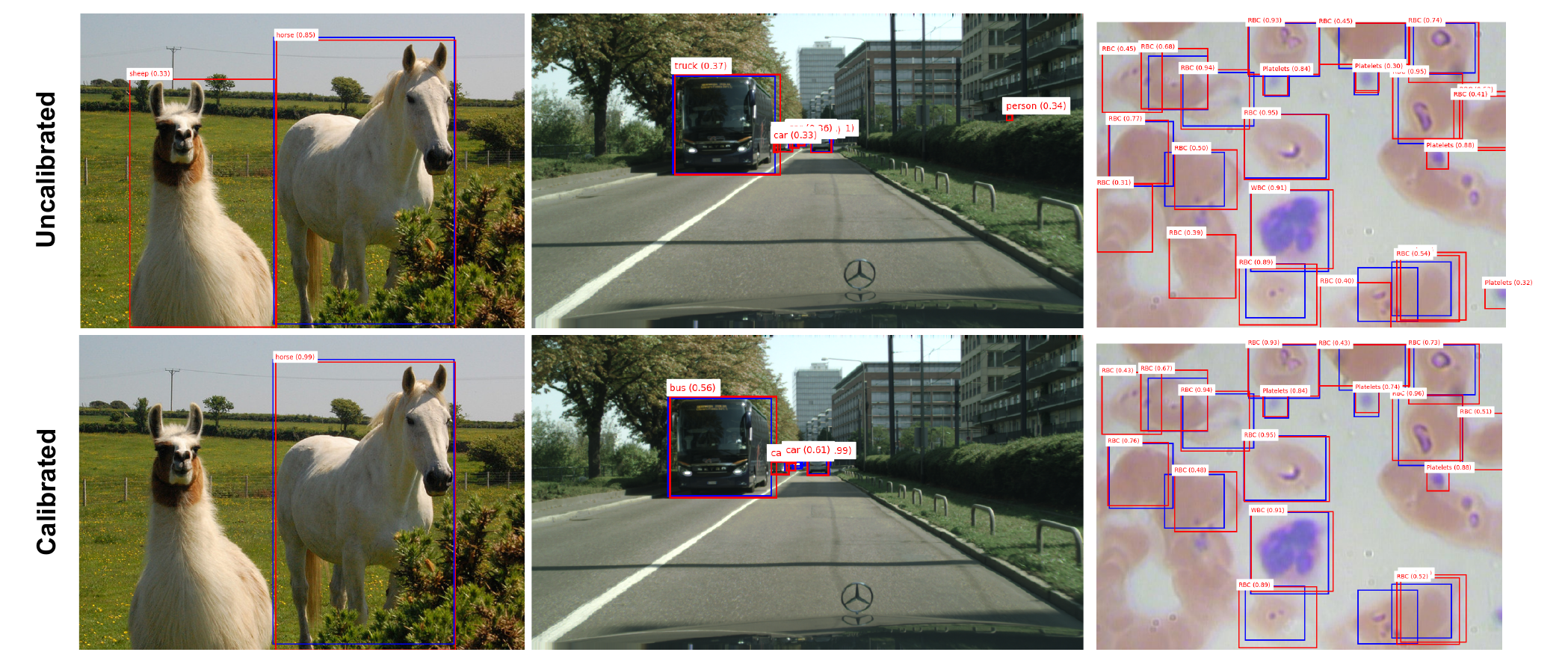}
\caption{Qualitative calibration results on the COCO \cite{lin2014microsoft}, Cityscapes \cite{cordts2016cityscapes}, and BCCD \cite{BCCD2019} datasets. Predictions are shown in red and ground truth in blue. Results compare our approach (with Platt Scaling) against the uncalibrated baseline \cite{zhu2021deformable}.
\vspace{-3mm}}
\label{fig:examples}
\end{figure*}

We demonstrate the effectiveness of our unconventional approach through extensive experiments on both transformer-based \cite{zhu2021deformable,zhang2022dino, zong2023detrs, liu2021swin} and CNN-based detectors \cite{Ren_2017, zhang2021varifocalnet, feng2021tood}. Our evaluation spans four diverse in-domain scenarios \cite{lin2014microsoft,cordts2016cityscapes,majchrowska2025assessing,BCCD2019} and three out-of-domain settings \cite{hendrycks2018benchmarking,SDHV18,yu2020bdd100k}, including large-scale object detection on the COCO dataset \cite{lin2014microsoft}. 
Across experiments, our method consistently outperforms train-time and post-hoc baselines. On COCO, it achieves a D-ECE of $0.4$, compared to $1.3$ for a traditional post-hoc calibrator \cite{kuzucu2024calibration} and $8.7$ for Cal-DETR \cite{munir2023cal}, the strongest train-time approach.
Some example calibrations of images from different domains are shown in Figure~\ref{fig:examples}.

\section{Related Work}

Over the past decade numerous post-hoc calibration methods have been proposed to improve the reliability of predictive confidence estimates, primarily in the context of image classification \cite{guo2017calibration,zhang2020mix,tomani2022parameterized}. In contrast the calibration of object detection models has received comparatively little attention \cite{kuppers2020multivariate,kuzucu2024calibration}.

Traditional post-hoc techniques like histogram binning \cite{zadrozny2001learning} group predictions into fixed confidence intervals and learn representative calibrated scores by minimizing the squared error on a held-out dataset. Isotonic regression (IR) \cite{zadrozny2002transforming} generalizes this by adaptively learning the interval boundaries yielding a non-parametric piecewise-constant mapping between confidence and precision. Platt scaling (PS) \cite{platt1999probabilistic} fits a logistic regression model to map raw scores to calibrated probabilities while temperature scaling (TS) \cite{guo2017calibration} simplifies this approach using a single scalar temperature to rescale logits preserving model accuracy while aligning confidence with accuracy.

Although these methods have been successful in classification tasks applying them directly to object detection is not straightforward. Detection tasks involve structured outputs multiple predictions per image class imbalance and varying spatial precision.
Kuzucu et al. \cite{kuzucu2024calibration} highlight these challenges in their recent work and propose an object detection-specific calibration framework addressing key pitfalls such as inappropriate calibration metrics improperly trained detectors and over-reliance on held-out calibration sets. Their findings emphasize the need for detection-aware calibration strategies that consider the unique characteristics of the task. Building on this foundation we aim to revolutionize post-hoc calibration for object detection by eliminating the need for dedicated held-out data entirely while preserving or even improving calibration performance.

Recent research indicates a rising interest in calibrating object detection models during training. Typically these methods introduce additional auxiliary loss terms that guide the model toward better-calibrated confidence estimates \cite{muller2019does,pereyra2017regularizing,hebbalaguppe2022stitch,munir2023bridging,munir2023cal}. Many of these losses either maximize predictive entropy or penalize overconfident incorrect predictions. While most methods focus on image classification, BPC \cite{munir2023bridging} is among the first train-time calibration approaches tailored for object detection. It introduces constraints that align multi-class confidence scores with the corresponding IoU values directly addressing the spatial and categorical uncertainty inherent to detection tasks.
Cal-DETR \cite{munir2023cal} extends this line of work by integrating train-time calibration into detection transformers. It combines uncertainty-guided logit modulation with a logit mixing regularizer achieving improved calibration across both in-domain and out-of-domain settings.
However despite its effectiveness train-time calibration approaches require significant changes to the training pipeline introduces additional hyperparameter and is tied to specific model architectures. In contrast our method retains the simplicity and model-agnostic nature of post-hoc calibration.

\section{Method}

\subsection{Preliminaries}

A model is well \textit{calibrated} when its predicted confidence aligns with its actual accuracy. An \textit{uncalibrated} model tends to produce over- or under-confident predictions. To address this, the model should output a confidence score that reflects the true likelihood of a correct prediction.  

Let $ \mathcal{O} $ be a detector that predicts a bounding box $ \hat{b} $, class label $ \hat{c} $, and confidence $ \hat{z} $. The detector is calibrated if \cite{kuppers2020multivariate}:
\begin{equation}
    \mathbb{P}(F = 1 \mid \hat{z} = z) = z,\quad \forall z \in [0,1]
\end{equation}
where $ \mathbb{P}(F = 1 \mid \hat{z} = z) $ is the precision $\rho$ at confidence $ z $. A prediction is considered \textit{true positive (TP)} ($ F = 1 $) if the predicted class matches the ground truth ($ \hat{c} = c $) and the Intersection over Union (IoU) between $ \hat{b} $ and $ b $ exceeds a threshold $ \tau $:
\begin{equation}
    F = \mathds{1}[\text{IoU}(\hat{b},b) \geq \tau] \cdot \mathds{1}[\hat{c} = c]
    \label{eq:2}
\end{equation}
Otherwise, $ F = 0 $ indicates a \textit{false positive (FP)}. 

The miscalibration of a detector can be quantified using the \textit{Detection Expected Calibration Error} (D-ECE) \cite{kuppers2020multivariate}, which measures the expected absolute deviation between predicted confidence and precision.
In practice, the confidence scores are partitioned into $ J $ bins. The empirical D-ECE is computed as
\begin{equation}
\text{D-ECE} = \sum_{j=1}^{J} \frac{|\hat{D}_j|}{|\hat{D}|} \left| \bar{z}_j - \rho(j) \right|,
\end{equation}
where $ \hat{D} $ is the set of all detections, $\hat{D}_j $ is the subset in the $ j $-th bin, $ \bar{z}_j $ is the average predicted confidence in bin $ j $, and $ \rho(j) $ is the corresponding empirical precision.

LaECE \cite{oksuz2023towards} extends D-ECE by treating object detection as a joint task of classification and localization. It matches confidence not only to precision but to the product of precision and the average IoU of true positives. To mitigate class imbalance, LaECE is computed per class.
Let $ \hat{D}_j^c $ be the detections of class $ c $ in bin $ j $, $ \bar{z}_j^c $ the average confidence, $ \rho(c,j) $ the precision, and $ \overline{\text{IoU}}(c,j) $ the average IoU of true positives. Then, LaECE is defined as
\begin{equation}
\text{LaECE} = \frac{1}{\mathcal{C}} \sum_{c=1}^{\mathcal{C}} \sum_{j=1}^{J} \frac{|\hat{D}_j^c|}{|\hat{D}^c|} \left| \bar{z}_j^c - \rho(c,j) \cdot \overline{\text{IoU}}(c,j) \right|
,
\end{equation}
where $ \mathcal{C} $ is the number of classes and $ \hat{D}^c $ is the set of all detections for class $ c $. Localization-aware
Adaptive Calibration Error (LaACE) follows the same formulation but replaces fixed-width bins with adaptive bins that contain approximately the same number of detections per class.

\subsection{Post-hoc Calibration without Held-Out Data}

\begin{figure}[t]
    \centering
    \begin{subfigure}[b]{0.45\textwidth}
        \centering
        \includegraphics[width=\linewidth]{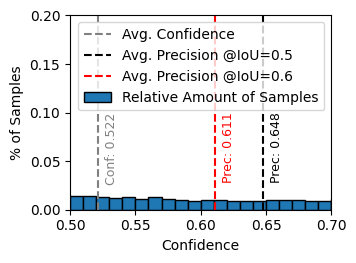}
        \caption{COCO Validation}
    \end{subfigure}
    \hfill
    \begin{subfigure}[b]{0.45\textwidth}
        \centering
        \includegraphics[width=\linewidth]{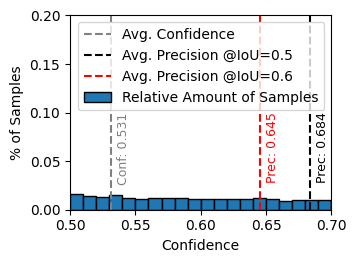}
        \caption{COCO MiniTrain}
    \end{subfigure}
    \caption{Excerpts from confidence histograms (100 bins) on the COCO \cite{lin2014microsoft} MiniTrain (5k images) and validation (5k images) sets.}
    \label{fig:val_vs_train}
\end{figure}

To address the limitations of current post-hoc calibration methods that rely on a dedicated held-out set, we introduce a simple yet principled alternative: reusing the training data itself for calibrator optimization without excluding it from model learning (Figure \ref{fig:ours}).
This design avoids reducing the effective training set size and is particularly advantageous in data-scarce domains. Our key contribution lies in showing that, with proper regularization,  training data can be safely repurposed for calibration without compromising reliability.

While the idea of reusing training data appears straightforward, naively applying it introduces overconfidence bias.
To address this, our method systematically redefines the true positive (TP) criterion during calibrator training. More formally, as shown in Equation \ref{eq:2}, a prediction is considered correct if the predicted class matches the ground truth and the Intersection over Union (IoU) between predicted and ground truth bounding boxes exceeds a threshold $\tau$. Unlike prior approaches, we enforce a stricter IoU threshold (e.g., $\tau=0.60$ on COCO) specifically for calibrator training. This threshold, determined through empirical search (Section \ref{sec:ablation}), acts as a regularizer by requiring higher-quality matches for TPs, thereby reducing overconfidence and improving alignment between calibration on training data and the target validation distribution.

This surrogate objective effectively mitigates overfitting to noisy or borderline detections by tightening the TP criterion only during calibrator training. Since calibration is applied to final model outputs, it naturally incorporates post-processing effects like Non-Maximum Suppression. Altogether, these elements allow us to repurpose training data as a surrogate for a held-out calibration set, removing the need for additional data while enhancing reliability and robustness.

Extensive experiments confirm the effectiveness of this strategy.
Figure \ref{fig:val_vs_train} compares confidence histograms from the COCO \textit{val} set (5k images) and a randomly sampled 5k-image subset of the training set (\textit{MiniTrain}), whose class distribution mirrors the full training set.
As calibration aims to align predicted confidence with empirical precision, the gap between these quantities is captured by the D-ECE.

At the standard IoU threshold of 
$\tau=0.50$, the precision–confidence gap is $12.6$ on COCO \textit{val}, but increases to $15.3$ on \textit{MiniTrain}, illustrating the bias introduced by reusing training data.
By raising $\tau$ to $0.60$ during calibrator training, the gap on \textit{MiniTrain} shrinks to $11.4$, nearly matching the validation distribution.
This illustrates that even a simple calibration strategy, combined with principled threshold adjustment, can yield reliable confidence estimates without held-out data.
\section{Evaluation}
Our comprehensive evaluations show that our post-hoc calibration method, used together with Platt Scaling (PS) and Isotonic Regression (IR) \cite{kuzucu2024calibration}, achieves strong performance when compared with both train-time calibration approaches and traditional post-hoc methods that require dedicated held-out calibration sets. In addition, we demonstrate that our method generalizes effectively across a wide range of object detectors and remains robust under domain shifts, highlighting its practical relevance for real-world applications.

\subsection{Experimental Settings}
We evaluate calibration performance across diverse domains, with detailed experimental settings provided in the supplementary material (Section \ref{sec:supp_imp_detail}). Our primary benchmarks are COCO \cite{michaelis2019benchmarking} and Cityscapes \cite{cordts2016cityscapes}, each split into \textit{MiniVal} for traditional post-hoc calibration and \textit{MiniTest} for evaluation \cite{kuzucu2024calibration}. To assess robustness under domain shift, we additionally use COCO-C \cite{hendrycks2018benchmarking} for COCO and Foggy Cityscapes \cite{SDHV18} as well as BDD100K \cite{yu2020bdd100k} (mapped to Cityscapes classes) for Cityscapes.
We further investigate scenarios with extremely limited data using two small medical datasets, AGAR-Vague \cite{majchrowska2025assessing} and BCCD \cite{BCCD2019}. For AGAR, a subset sampled from the training set is designated as the held-out calibration set for traditional post-hoc methods. In the case of BCCD, the validation split is used for traditional post-hoc calibration, while the test split is reserved for evaluation.

Across all datasets and benchmarks, we evaluate PS and IR as post-hoc calibration methods and report D-ECE and LaECE following established protocols. We use an IoU threshold of $\tau=0.50$ for evaluation, a fixed confidence threshold of $0.30$, and 10 bins for all metrics to maintain comparability with prior work \cite{munir2023cal, munir2023bridging, kuzucu2024calibration}. 

\subsection{SOTA Comparison on COCO}\label{sec:sota_coco}

\begin{table*}[t]
\centering
\caption{Comparison with state-of-the-art calibration methods on Deformable DETR \cite{zhu2021deformable} in terms of calibration error (D-ECE, LaECE, LaACE; lower is better) and detection accuracy (AP, AP\textsuperscript{50}; higher is better) on COCO (ID) and COCO-C (OD). Bold indicates the best result, underlined denotes the second best. }
\label{tab:sota}
\resizebox{\linewidth}{!}{
\begin{tabular}{llcccccccccc}
\toprule
\multirow{2}{*}{\textbf{Cal. Type}} &  \multirow{2}{*}{\textbf{Method}} &\multicolumn{5}{c}{\textbf{In-Domain (COCO \cite{lin2014microsoft})}} & \multicolumn{5}{c}{\textbf{Out-Domain (COCO-C \cite{hendrycks2018benchmarking,lin2014microsoft})}} \\ \cmidrule(lr){3-7} \cmidrule(lr){8-12}
&  & \textbf{D-ECE} & \textbf{LaECE} & \textbf{LaACE} & \textbf{AP} & \textbf{AP\textsuperscript{50}} & \textbf{D-ECE} & \textbf{LaECE} & \textbf{LaACE} & \textbf{AP} & \textbf{AP\textsuperscript{50}} \\
\midrule
\multirow{1}{*}{Uncal.} & - & 12.8 & 13.3 & 30.4 & 44.2 & 62.5 & 10.6 & 17.9 & 33.6 & 22.3 & 33.7 \\
\midrule
\multirow{5}{*}{\shortstack[l]{Train- \\ Time}}
& MbLS \cite{liu2022devil} & 15.6 & 16.3 & 33.3 & 44.3 & 63.1 & 12.7 & 19.0 & 35.1 & 20.7 & 31.6 \\
& MDCA \cite{hebbalaguppe2022stitch} & 12.2 & 13.5 & 30.7 & 43.8 & 62.5 & 10.4 & \textbf{18.0} & 33.9 & 20.6 & 31.3 \\
& TCD \cite{munir2022towards} & 12.4 & 13.1 & 30.6 & 44.0 & 62.8 & 10.6 & \underline{18.2} & 33.7 & 20.8 & 31.7 \\
& BPC \cite{munir2023bridging} & 9.8 & 13.1 & 29.5 & 43.6 & 62.4 & 8.6 & \underline{18.2} & 32.9 & 20.6 & 31.4 \\
& Cal-DETR \cite{munir2023cal} & 8.7 & 12.9 & 28.6 & 44.4 & 64.1 & 7.7 & \textbf{18.0} & 32.6 & 21.4 & 32.8 \\
\midrule
\multirow{4}{*}{\shortstack[l]{Post-hoc \\ w/ held-out \\ cal. set \cite{kuzucu2024calibration}}}
& PS (D-ECE) & 1.0 & 16.2 & 27.1 & 44.2 & 62.5 & \textbf{3.2} & 21.8 & 31.7 & 22.3 & 33.7 \\
& PS (LaECE) & 11.0 & 11.5 & 26.5 & 44.2 & 62.5 & 11.3 & 18.6 & 31.6 & 22.3 & 33.7 \\
& IR (D-ECE) & 1.3 & 15.8 & 27.0 & 43.7 & 62.4 & \underline{3.3} & 21.0 & 31.7 & 22.3 & 33.7 \\
& IR (LaECE) & 10.1 & \underline{9.1} & \textbf{25.7} & 43.7 & 62.4 & 9.9 & 18.5 & \textbf{30.5} & 22.3 & 33.7 \\
\midrule
\multirow{4}{*}{\shortstack[l]{Post-hoc \\ w/o held-out \\ cal. set (ours)}}
& PS (D-ECE) & \underline{0.8} & 16.2 & 26.9 & 44.2 & 62.5 & 3.5 & 21.6 & 31.3 & 22.3 & 33.7 \\
& PS (LaECE) & 9.5 & 12.2 & \underline{26.2} & 44.2 & 62.5 & 11.0 & 18.4 & 31.3 & 22.3 & 33.7 \\
& IR (D-ECE) & \textbf{0.4} & 15.2 & 26.8 & 43.7 & 62.4 & \textbf{3.2} & 20.7 & 31.4 & 22.3 & 33.7 \\
& IR (LaECE) & 10.1 & \textbf{9.0} & \textbf{25.7} & 43.7 & 62.4 & 9.4 & 18.5 & \underline{30.6} & 22.3 & 33.7 \\
\bottomrule
\end{tabular}}
\end{table*}

\begin{figure*}[h!]
    \begin{subfigure}[b]{0.32\textwidth}
        \centering
        \includegraphics[width=\linewidth]{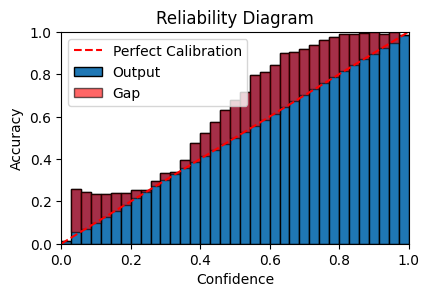}
        \caption{Uncal. \cite{zhu2021deformable}}
    \end{subfigure}
    \hfill
    \begin{subfigure}[b]{0.32\textwidth}
        \centering
        \includegraphics[width=\linewidth]{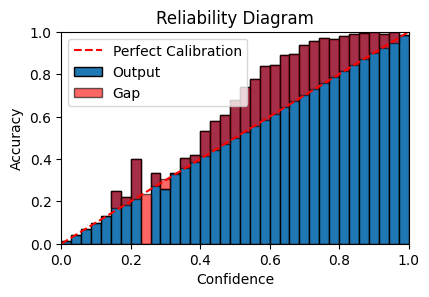}
        \caption{TCD \cite{munir2022towards}}
    \end{subfigure}
    \begin{subfigure}[b]{0.32\textwidth}
        \centering
        \includegraphics[width=\linewidth]{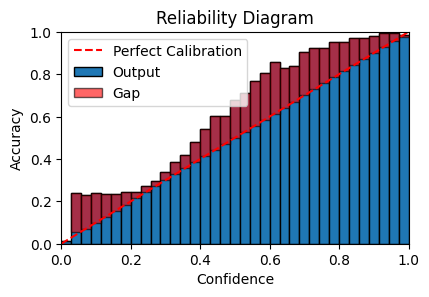}
        \caption{BPC \cite{munir2023bridging}}
    \end{subfigure}
    \hfill
    \begin{subfigure}[b]{0.32\textwidth}
        \centering
        \includegraphics[width=\linewidth]{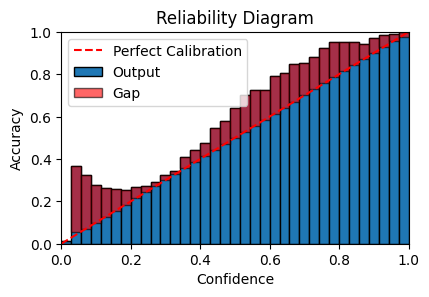}
        \caption{Cal-DETR \cite{munir2023cal}}
    \end{subfigure}
    \hfill
    \begin{subfigure}[b]{0.32\textwidth}
        \centering
        \includegraphics[width=\linewidth]{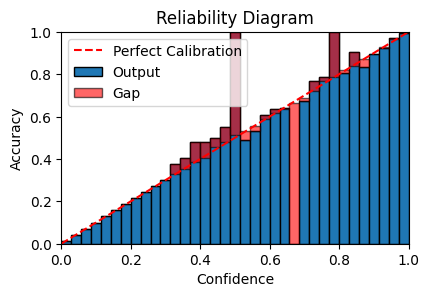}
        \caption{IR \cite{kuzucu2024calibration}}
    \end{subfigure}
    \hfill
    \begin{subfigure}[b]{0.32\textwidth}
        \centering
        \includegraphics[width=\linewidth]{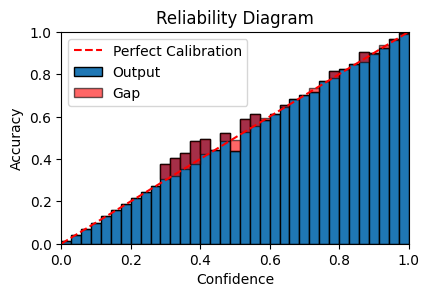}
        \caption{IR (Ours)}
    \end{subfigure}
    \caption{Reliability Diagrams of Deformable DETR \cite{zhu2021deformable} on COCO \cite{lin2014microsoft} visualizing the calibration error and a perfect detection calibration.}
    \label{fig:RD}
\end{figure*}

In our first experiment, we perform a detailed evaluation and comparison with the state-of-the-art in train-time \cite{munir2023cal,munir2023bridging,munir2022towards, pathiraja2023multiclass,liu2022devil,hebbalaguppe2022stitch} and post-hoc \cite{kuzucu2024calibration} calibration. Table \ref{tab:sota} present our comprehensive results in terms of calibration quality and detection accuracy on both COCO (ID) and COCO-C (OD) datasets using Deformable DETR (D-DETR) \cite{zhu2021deformable} with a ResNet-50 backbone, which serves as the common base model in most prior work \cite{kuzucu2024calibration,munir2023bridging,munir2023cal}. Our calibrators are trained on a 5k subset of the training set (\textit{MiniTrain}) using a stricter IoU threshold of $\tau=0.60$, chosen based on our ablation studies (Section \ref{sec:ablation}).

The results summarized in Table~\ref{tab:sota} clearly demonstrate the effectiveness of our approach. Without the need for a separate held-out calibration set, our method consistently outperforms existing train-time calibration techniques and matches or exceeds the performance of traditional post-hoc calibration methods. For example, IR optimized for D-ECE achieves an impressively low calibration error of $0.4$ on COCO and $3.2$ on COCO-C, significantly outperforming the best train-time method, Cal-DETR \cite{munir2023cal}, which records errors of $8.7$ and $7.7$, respectively. Furthermore, our approach surpasses traditional IR trained on the held-out \textit{MiniVal} set, which achieves errors of $1.3$ and $3.3$. Our PS and IR variants optimized for LaECE also deliver highly competitive LaECE and LaACE scores, frequently matching or exceeding the best held-out calibration baselines. The reliability diagrams shown in Figure~\ref{fig:RD} further confirm that our method produces well-calibrated predictions across all confidence levels. For a complementary comparison using model-dependent LRP confidence thresholds \cite{oksuz2021one} proposed by Kuzucu et al. \cite{kuzucu2024calibration}, instead of the fixed threshold employed here, please refer to the supplementary material (Section \ref{sec:supp_sota}).

\subsection{Post-hoc Calibration Comparison on Cityscapes}

\begin{table*}[t]
\centering
\footnotesize
\caption{Comparison of post-hoc calibration methods in terms of calibration quality (D-ECE, LaECE; lower is better) and detection accuracy (AP, AP\textsuperscript{50}; higher is better) on Cityscapes \cite{cordts2016cityscapes} (ID), Foggy Cityscapes \cite{SDHV18} (OD), and BDD100k \cite{yu2020bdd100k} (OD). Evaluations are performed using three different object detection models \cite{zhu2021deformable, zhang2022dino,Ren_2017} trained on Cityscapes.}
\setlength{\tabcolsep}{4pt}
\resizebox{\linewidth}{!}{
\begin{tabular}{clccccccccccccc}
\toprule
\multirow{2}{*}{\textbf{Model}} & \multirow{2}{*}{\textbf{Cal. Type}} & \multirow{2}{*}{\textbf{Method}} & \multicolumn{4}{c}{\textbf{ID (Cityscapes \cite{cordts2016cityscapes})}} & \multicolumn{4}{c}{\textbf{OD (Foggy Cityscapes \cite{SDHV18})}} & \multicolumn{4}{c}{\textbf{OD (BDD100k \cite{yu2020bdd100k})}} \\
\cmidrule(lr){4-7} \cmidrule(lr){8-11} \cmidrule(lr){12-15}
& & & \textbf{D-ECE} & \textbf{LaECE} & \textbf{AP} & \textbf{AP\textsuperscript{50}} & \textbf{D-ECE} & \textbf{LaECE} & \textbf{AP} & \textbf{AP\textsuperscript{50}} & \textbf{D-ECE} & \textbf{LaECE} & \textbf{AP} & \textbf{AP\textsuperscript{50}} \\
\midrule
\multirow{7}{*}{\rotatebox{90}{D-DETR \cite{zhu2021deformable}}} 
& Uncal. & - & 10.8 & 14.1 & 34.1 & 59.1 & 10.8 & 13.5 & 26.0 & 42.8 & 8.8 & 27.9 & 6.5 & 15.7 \\ \cmidrule(lr){2-15}
& \multirow{2}{*}{\shortstack[l]{Post-hoc w/  OD cal. \\ set (BDD100k)}} & PS & 8.5 & 16.7 & 34.1 & 59.1 & 7.7 & 16.7 & 26.0 & 42.8 & 2.1 & 28.5 & 6.5 & 15.7 \\
& & IR & 8.2 & 15.2 & 32.9 & 56.7 & 7.3 & 15.8 & 23.4 & 38.0 & 2.4 & 29.9 & 5.9 & 14.2 \\\cmidrule(lr){2-15}
& \multirow{2}{*}{\shortstack[l]{Post-hoc w/ \\ held-out cal. set}} & PS & 1.4 & 20.3 & 34.1 & 59.1 & 3.4 & 18.0 & 26.0 & 42.8 & 10.8 & 35.1 & 6.5 & 15.7 \\
& & IR & 1.1 & 19.9 & 33.0 & 56.7 & 2.7 & 18.0 & 23.5 & 38.1 & 11.4 & 36.7 & 5.9 & 14.2 \\\cmidrule(lr){2-15}
& \multirow{2}{*}{\shortstack[l]{Post-hoc w/o \\ held-out cal. set (ours)}} & PS & 1.5 & 20.7 & 34.1 & 59.1 & 3.8 & 18.3 & 26.0 & 42.8 & 10.7 & 35.4 & 6.5 & 15.7 \\
& & IR & 1.2 & 19.4 & 33.2 & 56.9 & 2.9 & 18.2 & 23.5 & 38.1 & 11.6 & 37.5 & 5.9 & 14.2 \\
\midrule 
\multirow{7}{*}{\rotatebox{90}{DINO \cite{zhang2022dino}}} 
& Uncal. & - & 4.5 & 15.4 & 44.2 & 65.2 & 8.0 & 20.1 & 30.4 & 45.1 & 3.1 & 28.6 & 10.3 & 20.6 \\ \cmidrule(lr){2-15}
& \multirow{2}{*}{\shortstack[l]{Post-hoc w/  OD cal. \\ set (BDD100k)}} & PS & 4.8 & 16.1 & 44.2 & 65.2 & 8.2 & 13.7 & 30.4 & 45.1 & 3.4 & 28.6 & 10.3 & 20.6 \\
& & IR & 4.8 & 15.2 & 41.1 & 59.1 & 8.1 & 12.1 & 26.9 & 38.8 & 2.5 & 28.6 & 9.0 & 17.5 \\\cmidrule(lr){2-15}
& \multirow{2}{*}{\shortstack[l]{Post-hoc w/ \\ held-out cal. set}} & PS & 1.5 & 19.3 & 44.2 & 65.2 & 3.5 & 15.6 & 30.4 & 45.1 & 7.4 & 34.0 & 10.3 & 20.6 \\
& & IR & 1.7 & 18.5 & 41.1 & 59.1 & 3.5 & 14.9 & 26.7 & 38.6 & 7.5 & 33.8 & 9.0 & 17.5 \\\cmidrule(lr){2-15}
& \multirow{2}{*}{\shortstack[l]{Post-hoc w/o \\ held-out cal. set (ours)}} & PS & 1.6 & 18.0 & 44.2 & 65.2 & 3.6 & 16.0 & 30.4 & 45.1 & 7.7 & 34.2 & 10.3 & 20.6 \\
& & IR & 1.4 & 18.5 & 41.2 & 59.2 & 2.3 & 16.3 & 26.8 & 38.8 & 8.0 & 34.5 & 9.0 & 17.5 \\
\midrule
\multirow{7}{*}{\rotatebox{90}{Faster R-CNN \cite{Ren_2017}}}
& Uncal. & - & 7.6 & 25.5 & 41.1 & 63.9 & 5.2 & 21.6 & 29.7 & 44.9 & 15.3 & 41.2 & 10.3 & 20.0 \\\cmidrule(lr){2-15}
& \multirow{2}{*}{\shortstack[l]{Post-hoc w/  OD cal. \\ set (BDD100k)}} & PS & 2.6 & 15.6 & 41.1 & 63.9 & 3.8 & 13.5 & 29.7 & 44.9 & 3.0 & 28.6 & 10.3 & 20.0 \\
& & IR & 2.7 & 15.5 & 40.9 & 63.5 & 3.7 & 12.3 & 29.6 & 44.8 & 3.1 & 29.7 & 10.2 & 19.9 \\\cmidrule(lr){2-15}
& \multirow{2}{*}{\shortstack[l]{Post-hoc w/ \\ held-out cal. set}} & PS & 1.5 & 17.8 & 41.1 & 63.9 & 2.0 & 15.2 & 29.7 & 44.9 & 6.2 & 31.2 & 10.3 & 20.0 \\
& & IR & 1.6 & 17.6 & 40.9 & 63.5 & 2.5 & 14.0 & 29.6 & 44.8 & 6.3 & 31.2 & 10.2 & 19.9 \\\cmidrule(lr){2-15}
& \multirow{2}{*}{\shortstack[l]{Post-hoc w/o \\ held-out cal. set (ours)}} & PS & 2.7 & 19.4 & 41.1 & 63.9 & 3.8 & 16.5 & 29.7 & 44.9 & 6.2 & 34.4 & 10.3 & 20.0 \\
& & IR & 2.6 & 19.5 & 41.0 & 63.5 & 3.7 & 16.8 & 29.6 & 44.8 & 6.6 & 34.9 & 10.2 & 19.9 \\
\bottomrule
\end{tabular}}
\label{tab:cityscapes-foggy-bdd}
\vspace{-3mm}
\end{table*}

Table \ref{tab:cityscapes-foggy-bdd} presents a comparison of calibration quality and detection accuracy for various post-hoc calibration methods applied to three popular object detection models, with and without Non-Maximum Suppression: D-DETR \cite{zhu2021deformable}, DINO \cite{zhang2022dino}, and Faster R-CNN \cite{Ren_2017}, all trained on Cityscapes. Evaluations are performed using a fixed IoU threshold $\tau = 0.50$ on Cityscapes \textit{MiniTest}, Foggy Cityscapes \textit{MiniTest}, and BDD100k \textit{val}. Our calibration methods are trained at IoU thresholds of $\tau = 0.60$ for D-DETR, $\tau = 0.75$ for DINO, and $\tau = 0.70$ for Faster R-CNN, using all available training images. The optimal IoU threshold for calibrator training is selected based on the best performance on Cityscapes \textit{MiniVal}, which also serves as the held-out calibration set for traditional post-hoc methods. In addition to our calibration strategy (Figure \ref{fig:ours}) and the traditional approach using Cityscapes \textit{MiniVal} as a held-out calibration set (Figure \ref{fig:split_val}), we employ the BDD100K \textit{MiniTrain} subset as an additional OD calibration set (Figure \ref{fig:cal_od}). All calibrators are trained to optimize the D-ECE metric.

Across all models and datasets, the uncalibrated detectors display relatively high D-ECE and LaECE values, indicating poor calibration. Our proposed post-hoc calibration method delivers competitive calibration performance compared to traditional post-hoc methods that rely on extra calibration data. For example, on ID data using D-DETR, our IR method achieves a D-ECE of $1.2$, closely matching the $1.1$ obtained by IR with a held-out calibration set, while maintaining comparable AP. On Foggy Cityscapes, our IR achieves a D-ECE of $2.9$, significantly improving upon the uncalibrated baseline of $10.8$ and closely matching the best post-hoc results obtained with held-out calibration data.

Similar patterns are observed with DINO, where our approach delivers comparable or better calibration quality than traditional methods without relying on held-out calibration sets, demonstrating robustness and practical applicability. Detection accuracy remains stable across all settings, confirming that improved calibration does not come at the expense of performance. For a detailed ablation study on the impact of the IoU threshold choice for calibrator training on Cityscapes, please refer to the supplementary material (Section \ref{sec:supp_iou_ablation}).

\subsection{Post-hoc Comparison on Tiny Datasets}

\begin{table*}[t]
\centering
\footnotesize
\caption{Comparison of post-hoc calibration methods in terms of calibration quality (D-ECE, LaECE; lower is better) and detection accuracy (AP, AP\textsuperscript{50}; higher is better) on AGAR-Vague \cite{majchrowska2025assessing} and BCCD \cite{BCCD2019}. The additional held-out calibration set of AGAR is sampled from the training data. $*$ indicates that all available data was used to train the detection model.}
\label{tab:medical}
\resizebox{\linewidth}{!}{
\begin{tabular}{lccccccccccc}
\toprule
\multirow{2}{*}{\textbf{Cal. Type}} & \multirow{2}{*}{\textbf{Method}} 
& \multicolumn{5}{c}{\textbf{AGAR \cite{majchrowska2025assessing}}} & \multicolumn{5}{c}{\textbf{BCCD \cite{BCCD2019}}} \\
\cmidrule(lr){3-7} \cmidrule(lr){8-12}
 & & \textbf{D-ECE} & \textbf{LaECE} & \textbf{LaACE} & \textbf{AP} & \textbf{AP\textsuperscript{50}} & \textbf{D-ECE} & \textbf{LaECE} & \textbf{LaACE} & \textbf{AP} & \textbf{AP\textsuperscript{50}} \\
\midrule

\multirow{2}{*}{Uncal.} & D-DETR \cite{zhu2021deformable} & 8.5 & 10.3 & 21.8 & 53.8 & 88.7 & 3.0 & 15.8 & 23.5 & 53.9 & 79.6 \\
& D-DETR* & 9.2 & 9.8 & 21.5 & 55.3 & 90.1 & 6.4 & 13.4 & 21.4& 55.3 & 83.3 \\ \hline

\multirow{2}{*}{{\shortstack[l]{Post-hoc w/ \\ held-out cal. set}}}
& PS & 2.1 & 17.5 & 23.4 & 53.8 & 88.7 & 3.1 & 14.9 & 23.1 & 53.9 & 79.6 \\
& IR & 2.1 & 18.1 & 23.5 & 52.4 & 87.4 & 2.6 & 13.6 & 22.3 & 52.6 & 77.3 \\ \hline

\multirow{4}{*}{{\shortstack[l]{Post-hoc w/o \\ held-out cal. set}}}
& PS & 2.2 & 16.7 & 23.4 & 53.8 & 88.7 & 4.5 & 16.1 & 24.0 & 53.9 & 79.6 \\
& IR & 2.1 & 17.8 & 23.1 & 52.4 & 87.4 & 2.9 & 13.8 & 21.0  & 52.6 & 77.3 \\
& PS* & 2.5 & 17.1 & 23.4 & 55.3 & 90.1 & 6.0 & 13.5 & 21.3 & 55.3 & 83.3 \\
& IR* & 3.0 & 17.9 & 23.2 & 54.7 & 89.2 & 4.3 & 11.2 & 18.8 & 54.0 & 80.7 \\
\bottomrule
\end{tabular}}
\end{table*}

Table \ref{tab:medical} compares the performance of Platt Scaling and Isotonic Regression applied to D-DETR on two small-scale medical datasets: AGAR-V \cite{majchrowska2025assessing} and BCCD \cite{BCCD2019}, each comprising fewer than 1,000 images. The IoU threshold during training our calibrators is set to $\tau = 0.70$ for AGAR and $\tau = 0.75$ for BCCD. All calibrators are trained to optimize D-ECE metric.
Methods marked with a $*$ were trained using all available data, including the held-out calibration set. This configuration is only possible with our proposed post-hoc calibration approach, which does not require dedicated held-out data. 

In data-scarce scenarios, common in medical imaging, the advantage of utilizing all available data is particularly significant. For example, on AGAR, our IR method trained on the full dataset (IR*) achieves a D-ECE of $3.0$, which is competitive with post-hoc methods relying on held-out calibration sets (D-ECE around $2.1$), while also delivering higher AP ($54.7$ compared to $52.4$). Similarly, on BCCD, IR* reduces LaECE to $11.2$, outperforming both the uncalibrated baseline and other post-hoc methods, while improving detection accuracy with an AP of $54.0$ compared to $52.6$. Overall, these results demonstrate that our calibration method can effectively utilize the entire dataset during training, leading to improved calibration and detection performance in low-data settings where reserving a held-out calibration set is costly.

\subsection{Ablation Studies}\label{sec:ablation}

\begin{figure*}[t]
    \centering
    \begin{subfigure}[b]{0.49\textwidth}
        \centering
        \includegraphics[width=\linewidth]{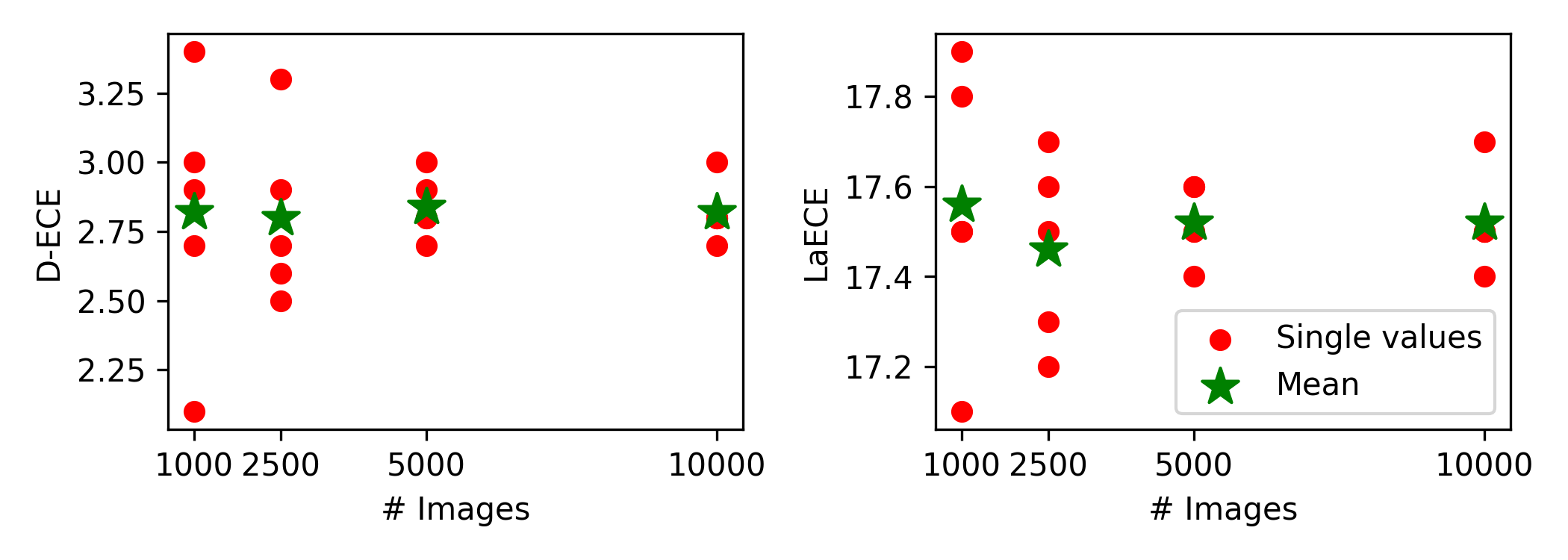}
        \caption{PS D-ECE-optimized}
        \label{fig:ps1_metrics}
    \end{subfigure}
    \hfill
    \begin{subfigure}[b]{0.49\textwidth}
        \centering
        \includegraphics[width=\linewidth]{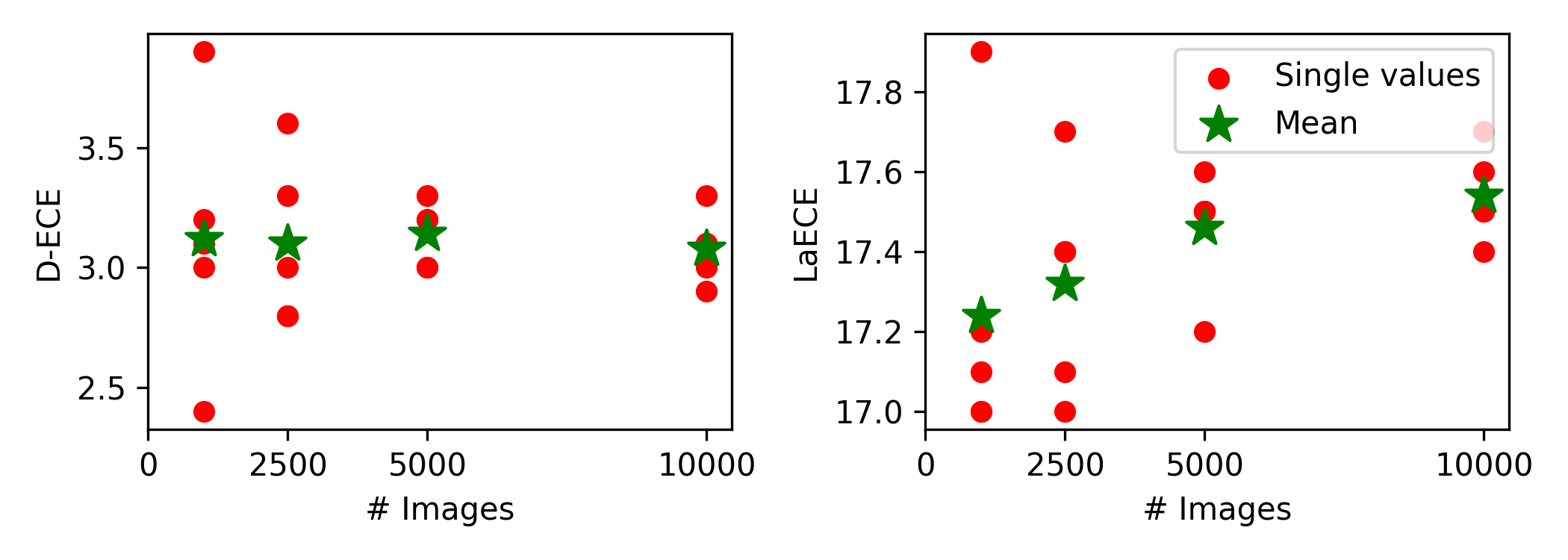}
        \caption{IR D-ECE-optimized}
        \label{fig:ir1_metrics}
    \end{subfigure}
    \\
    \begin{subfigure}[b]{0.49\textwidth}
        \centering
        \includegraphics[width=\linewidth]{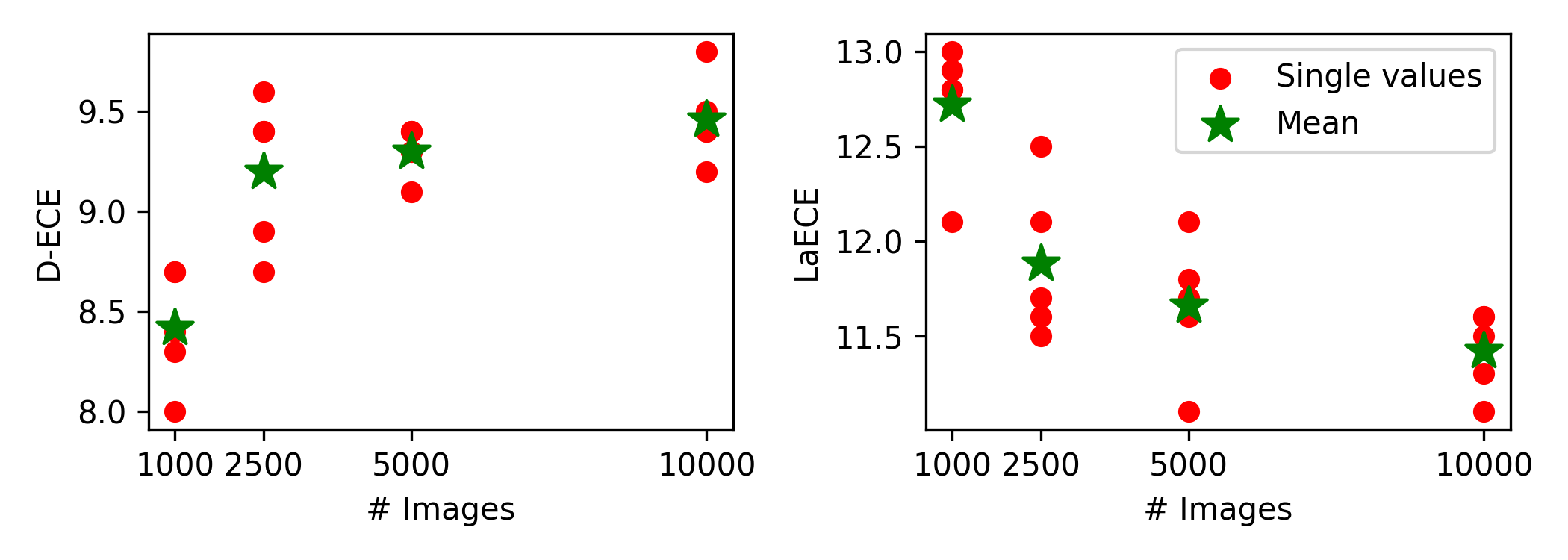}
        \caption{PS LaECE-optimized}
        \label{fig:ps2_metrics}
    \end{subfigure}
    \hfill
    \begin{subfigure}[b]{0.49\textwidth}
        \centering
        \includegraphics[width=\linewidth]{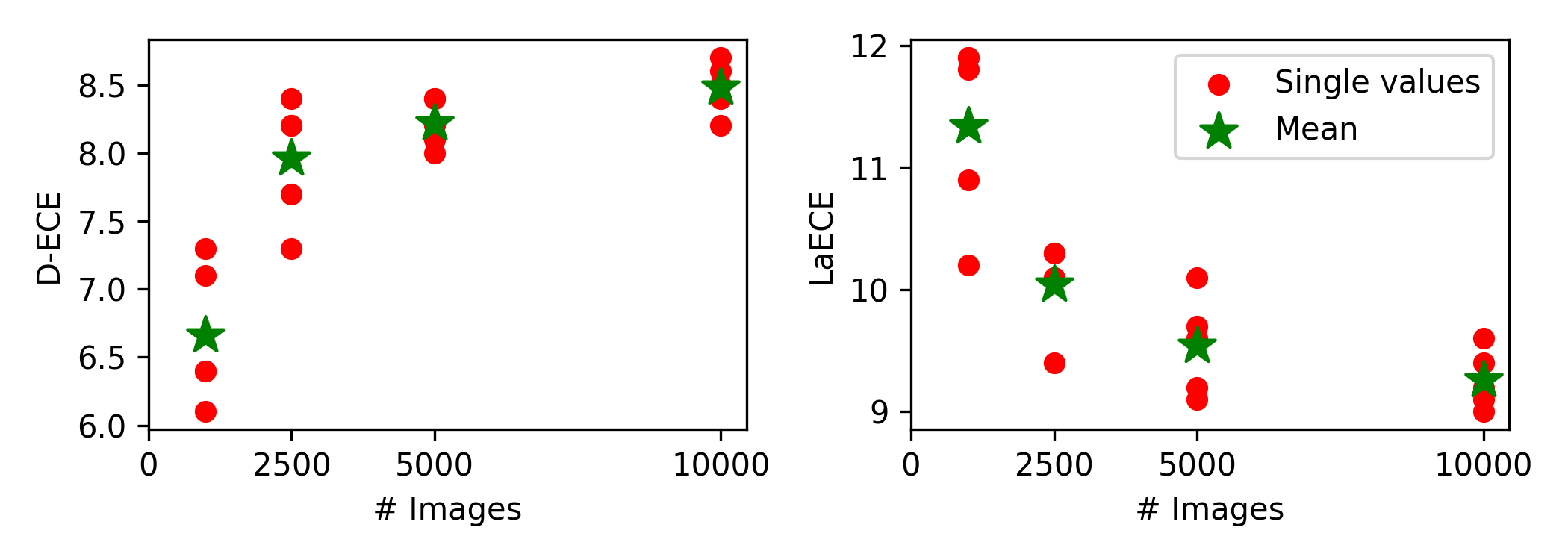}
        \caption{IR LaECE-optimized}
        \label{fig:ir2_metrics}
    \end{subfigure}
    \caption{Impact of calibration set size using COCO \cite{lin2014microsoft} train data and D-DETR \cite{zhu2021deformable}. Four different calibration set sizes are tested: [1k, 2.5k, 5k, 10k]. For each size, five subsets are randomly sampled. Individual results are shown as red dots, the mean performance for each calibration set size is shown by a green star. A fixed IoU threshold of $\tau = 0.50$ was used for both training and evaluation.}
    \label{fig:comparison}
\end{figure*}

\begin{table}[h!]
\centering
\footnotesize
\setlength{\tabcolsep}{3pt} 
\caption{Impact of calibration set size using different subsets from the COCO \cite{lin2014microsoft} training data and D-DETR \cite{zhu2021deformable}. Four calibration set sizes [1k, 2.5k, 5k, 10k] are evaluated and compared to the \textit{MiniVal} set. For each size, five random subsets were sampled, and the mean performance over these subsets is reported. A fixed IoU threshold of $\tau = 0.50$ was used during both training and evaluation.}
\label{tab:ablation}
\resizebox{\linewidth}{!}{
\begin{tabular}{lcccccccc}
\toprule
\multirow{2}{*}{\textbf{Cal.-Set}} 
& \multicolumn{2}{c}{\textbf{PS for D-ECE}} 
& \multicolumn{2}{c}{\textbf{PS for LaECE}} 
& \multicolumn{2}{c}{\textbf{IR for D-ECE}} 
& \multicolumn{2}{c}{\textbf{IR for LaECE}} \\ \cmidrule(lr){2-3} \cmidrule(lr){4-5} \cmidrule(lr){6-7} \cmidrule(lr){8-9}
& \textbf{D-ECE} & \textbf{LaECE} & \textbf{D-ECE} & \textbf{LaECE} & \textbf{D-ECE} & \textbf{LaECE} & \textbf{D-ECE} & \textbf{LaECE} \\
\midrule
MiniVal     & 1.0 & 16.2 & 11.0 & 11.5 & 1.3 & 15.8 & 10.1 & 9.1 \\
1k     & 2.8 & 17.6 & 8.4 & 12.7 & 3.1 & 17.2 & 6.7 & 11.3 \\
2.5k   & 2.8 & 17.5 & 9.2 & 11.9 & 3.1 & 17.3 & 8.0 & 10.0 \\
5k     & 2.8 & 17.5 & 9.3 & 11.7 & 3.1 & 17.5 & 8.2 & 9.5 \\
10k    & 2.8 & 17.5 & 9.5 & 11.4 & 3.1 & 17.5 & 8.5 & 9.3 \\
\bottomrule
\end{tabular}}
\end{table}

\textbf{Calibration Set:}
In our first ablation study, we analyze how the size of the calibration set influences post-hoc calibration performance, independently of the stricter IoU criterion. Table \ref{tab:ablation} and Figure \ref{fig:comparison} report results on COCO training subsets of increasing size, specifically 1k, 2.5k, 5k, and 10k images. For each size, five subsets are randomly sampled from the full 118k training set while preserving the original class distribution. A fixed IoU threshold of $\tau = 0.50$ is used during both training and evaluation.

Figure \ref{fig:comparison} illustrates the calibration quality of the individual subsets. As the size of the calibration set increases, the variance across subsets decreases, indicating that larger sets provide more stable and reliable calibration performance. From the table, we observe that even with only 1k samples, IR already achieves a D-ECE of $3.1$ and a LaECE of $17.2$, values that are comparable to those obtained with substantially larger sets. Increasing the size to 10k samples results in only marginal improvements, suggesting that moderate-sized calibration sets are sufficient for effective calibration. Nevertheless, larger sets include more instances of infrequent classes, which can improve robustness. The held-out \textit{MiniVal} split achieves the lowest D-ECE of $1.0$ with PS and a competitive LaECE of $16.2$. However, as we show in the following experiments, our proposed strategy surpasses this baseline without requiring a held-out set.

\textbf{IoU Threshold $\boldsymbol{\tau}$:}
In our second ablation study, we examine the choice of the IoU threshold $\tau$ for calibrator training. Tightening the definition of true positives is expected to mitigate overconfidence on familiar training samples and to reduce the shift between training and test distributions. To analyze this effect, we conduct a calibration sensitivity study on COCO \textit{MiniTest}, using the \textit{MiniVal} set as a held-out baseline and four additional calibration subsets sampled from the original training split. For each calibration set, we evaluate performance across seven IoU thresholds, ranging from $0.40$ to $0.70$.

\begin{figure}[t]
    \centering
    \begin{subfigure}[b]{0.48\textwidth}
        \centering
        \includegraphics[width=\linewidth]{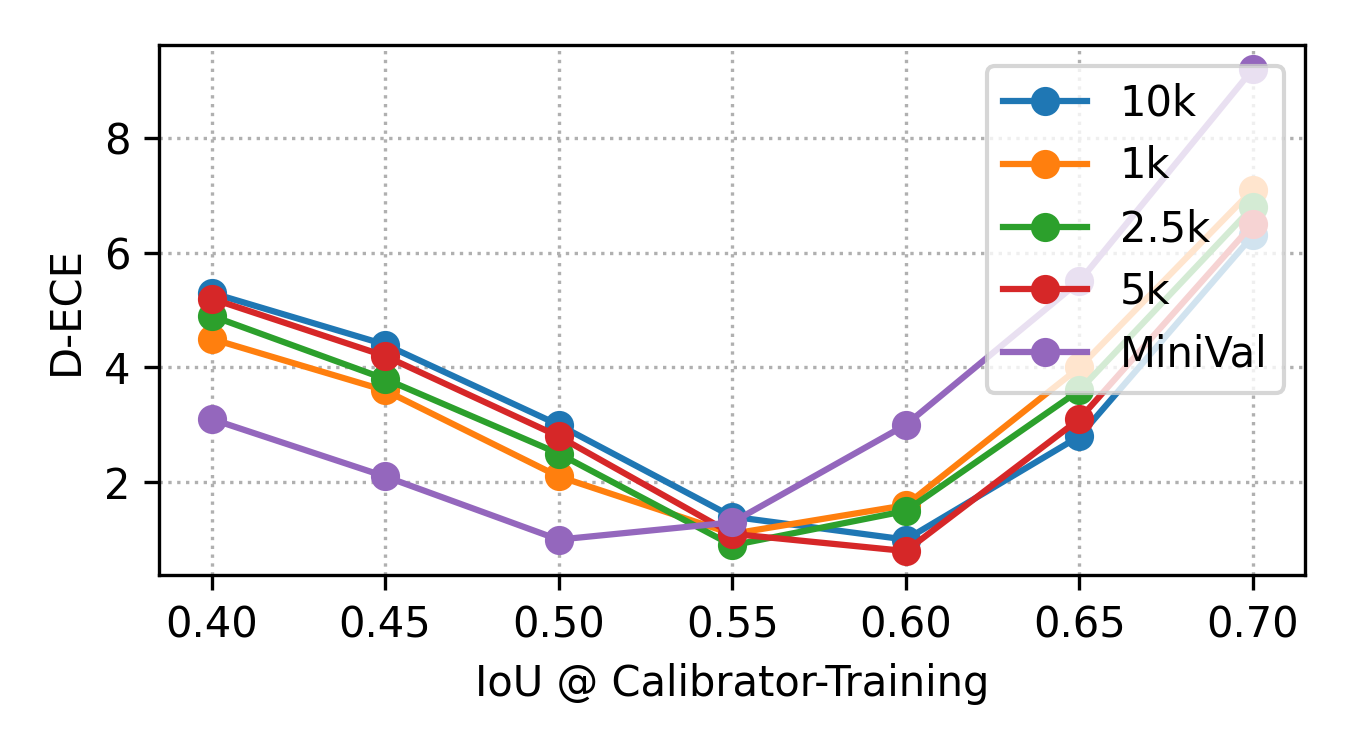}
        \caption{D-ECE for PS}
        \label{fig:ps_iou}
    \end{subfigure}
    \hfill
    \begin{subfigure}[b]{0.48\textwidth}
        \centering
        \includegraphics[width=\linewidth]{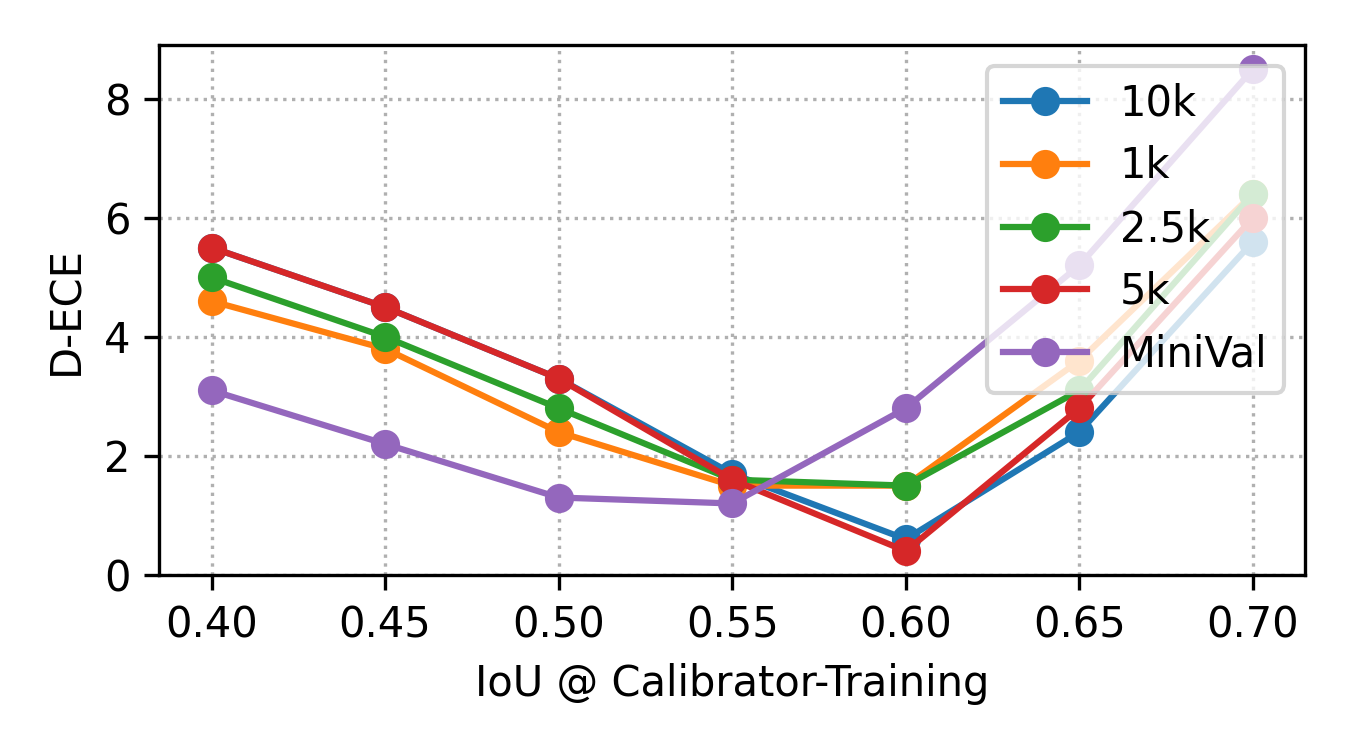}
        \caption{D-ECE for IR}
        \label{fig:ir_iou}
    \end{subfigure}
    \caption{Search for the optimal confidence threshold $\tau$ for training the post-hoc calibrator. We evaluate COCO \cite{lin2014microsoft} \textit{MiniVal} and four different calibration sets from the original \textit{Train} set.}
    \label{fig:comparison_iou}
\end{figure}

The results in Figure \ref{fig:comparison_iou} show that using known training data for calibration can substantially reduce D-ECE compared to using the held-out \textit{MiniVal} set. For held-out calibration, the optimal IoU threshold is $\tau = 0.50$, suggesting that no confidence adjustment is needed because the calibration distribution closely matches the test distribution. In contrast, when calibrating on subsets of the training data, the optimal threshold shifts to $\tau = 0.60$, reflecting a slight adjustment required to better align with the validation distribution. For instance, IR achieves its lowest D-ECE of $0.4$ at $\tau = 0.60$, and PS reaches its best value at the same threshold with a D-ECE of $0.8$. In both cases, the proposed calibration strategy outperforms the baseline that uses the held-out set. Similarly, Section~\ref{sec:supp_iou_ablation} of the supplementary material provides an additional study on Cityscapes conducted with three different detectors.

Based on these findings, we adopt a training subset of 5k images for all COCO experiments, as it consistently matches the performance of the larger 10k subset. For smaller datasets, including Cityscapes, AGAR, and BCCD, we use the full training set for calibration.

\section{Conclusion}

In this work, we present a simple yet principled post-hoc calibration method for object detectors that does not require a held-out dataset. We break with established conventions by reusing training data for calibrator optimization while systematically mitigating overconfidence bias. Our approach introduces a stricter IoU threshold during calibrator training, which acts as a regularizer and aligns predicted confidence with empirical precision. Unlike existing methods, which often rely on additional data splits or introduce training complexity, our approach offers a practical and modular solution that integrates seamlessly into existing pipelines.
Through extensive experiments on multiple datasets and model architectures, including both transformer-based and convolutional neural network detectors, we demonstrate that our method outperforms leading post-hoc and train-time calibration baselines. Our results emphasize that reliable confidence estimation in object detection is achievable even in data-scarce scenarios without compromising performance or adding training complexity.
Overall, our work shows that minimal yet principled interventions can yield substantial practical improvements in object detection calibration. Although our method is currently designed specifically for object detection, future research could investigate adapting similar principles to other downstream tasks; however, the IoU adjustment central to our approach is specific to detection and does not directly translate to other domains.

\subsubsection{Acknowledgments} This work was partially funded by the German Federal Ministry of Research, Technology and Space (BMFTR) in the project M\textsuperscript{2}Aind-DeepLearning (13FH8I08IA), and the German Research Foundation under grant INST874/9-1. 
\bibliographystyle{splncs04}
\bibliography{main}

@article{ebert2025enhancing,
  title={Enhancing robustness and generalization in microbiological few-shot detection through synthetic data generation and contrastive learning},
  author={Ebert, Nikolas and Stricker, Didier and Wasenm{\"u}ller, Oliver},
  journal={Computers in Biology and Medicine},
  year={2025}
}

@article{ebert2023plg,
  title={PLG-ViT: Vision Transformer with Parallel Local and Global Self-Attention},
  author={Ebert, Nikolas and Stricker, Didier and Wasenm{\"u}ller, Oliver},
  journal={Sensors},
  year={2023},
}

@inproceedings{ebert2023transformer,
  title={Transformer-based Detection of Microorganisms on High-Resolution Petri Dish Images},
  author={Ebert, Nikolas and Stricker, Didier and Wasenm{\"u}ller, Oliver},
  booktitle={International Conference on Computer Vision Workshops (ICCVW)},
  year={2023}
}

@inproceedings{he2016deep,
  title={Deep residual learning for image recognition},
  author={He, Kaiming and Zhang, Xiangyu and Ren, Shaoqing and Sun, Jian},
  booktitle={Conference on Computer Vision and Pattern Recognition (CVPR)},
  year={2016}
}

@inproceedings{touvron2021training,
  title={Training data-efficient image transformers \& distillation through attention},
  author={Touvron, Hugo and Cord, Matthieu and Douze, Matthijs and Massa, Francisco and Sablayrolles, Alexandre and J{\'e}gou, Herv{\'e}},
  booktitle={International Conference on Machine Learning (ICML)},
  year={2021},
}

@inproceedings{liu2021swin,
  title={Swin transformer: Hierarchical vision transformer using shifted windows},
  author={Liu, Ze and Lin, Yutong and Cao, Yue and Hu, Han and Wei, Yixuan and Zhang, Zheng and Lin, Stephen and Guo, Baining},
  booktitle={International Conference on Computer Vision (ICCV)},
  year={2021}
}

@inproceedings{lin2014microsoft,
  title={Microsoft coco: Common objects in context},
  author={Lin, Tsung-Yi and Maire, Michael and Belongie, Serge and Hays, James and Perona, Pietro and Ramanan, Deva and Doll{\'a}r, Piotr and Zitnick, C Lawrence},
  booktitle={European Conference on Computer Vision (ECCV)},
  year={2014},
}

@inproceedings{yu2020bdd100k,
  title={Bdd100k: A diverse driving dataset for heterogeneous multitask learning},
  author={Yu, Fisher and Chen, Haofeng and Wang, Xin and Xian, Wenqi and Chen, Yingying and Liu, Fangchen and Madhavan, Vashisht and Darrell, Trevor},
  booktitle={Conference on Computer Vision and Pattern Recognition},
  year={2020}
}

@article{majchrowska2025assessing,
  title={Assessing Microbial Colony Counting: A Deep Learning Approach with the AGAR Image Dataset},
  author={Majchrowska, Sylwia and Paw{\l}owski, Jaros{\l}aw and Gu{\l}a, Grzegorz and Bonus, Tomasz and Hanas, Agata and Loch, Adam and Pawlak, Agnieszka and Roszkowiak, Justyna and Golan, Tomasz and Drulis-Kawa, Zuzanna},
  journal={Neurocomputing},
  year={2025}
}

@INPROCEEDINGS{DiasDaCruz2020SVIRO,
  author = {Steve {Dias Da Cruz} and Oliver Wasenm\"uller and Hans-Peter Beise and Thomas Stifter and Didier Stricker},
  title = {SVIRO: Synthetic Vehicle Interior Rear Seat Occupancy Dataset and Benchmark},
  booktitle = {Winter Conference on Applications of Computer Vision (WACV)},
  year = {2020}
}

@inproceedings{cordts2016cityscapes,
  title={The cityscapes dataset for semantic urban scene understanding},
  author={Cordts, Marius and Omran, Mohamed and Ramos, Sebastian and Rehfeld, Timo and Enzweiler, Markus and Benenson, Rodrigo and Franke, Uwe and Roth, Stefan and Schiele, Bernt},
  booktitle={Conference on Computer Vision and Pattern Recognition (CVPR)},
  year={2016}
}

@inproceedings{shao2019objects365,
  title={Objects365: A large-scale, high-quality dataset for object detection},
  author={Shao, Shuai and Li, Zeming and Zhang, Tianyuan and Peng, Chao and Yu, Gang and Zhang, Xiangyu and Li, Jing and Sun, Jian},
  booktitle={International Conference on Computer Vision (ICCV)},
  year={2019}
}

@inproceedings{SDHV18,
  author = {Sakaridis, Christos and Dai, Dengxin and Hecker, Simon and Van Gool, Luc},
  title = {Model Adaptation with Synthetic and Real Data for Semantic Dense Foggy Scene Understanding},
  booktitle = {European Conference on Computer Vision (ECCV)},
  year = {2018},
}

@misc{BCCD2019,
    title        = {Blood Cell Images},
    key = {BCCD},
    year         = {2017},
    howpublished = {\url{https://github.com/Shenggan/BCCD_Dataset}},
    note         = {Accessed: 2026-01-13},
}

@article{oksuz2021one,
  title={One metric to measure them all: Localisation recall precision (lrp) for evaluating visual detection tasks},
  author={Oksuz, Kemal and Cam, Baris Can and Kalkan, Sinan and Akbas, Emre},
  journal={Transactions on Pattern Analysis and Machine Intelligence (TPAMI)},
  year={2021},
}

@article{Ren_2017,
   title={Faster R-CNN: Towards Real-Time Object Detection with Region Proposal Networks},
   journal={Transactions on Pattern Analysis and Machine Intelligence (TPAMI)},
   author={Ren, Shaoqing and He, Kaiming and Girshick, Ross and Sun, Jian},
   year={2017},
}

@inproceedings{zhu2021deformable,
title={Deformable DETR: Deformable Transformers for End-to-End Object Detection},
author={Xizhou Zhu and Weijie Su and Lewei Lu and Bin Li and Xiaogang Wang and Jifeng Dai},
booktitle={International Conference on Learning Representations (ICLR)},
year={2021},
}

@inproceedings{feng2021tood,
  title={Tood: Task-aligned one-stage object detection},
  author={Feng, Chengjian and Zhong, Yujie and Gao, Yu and Scott, Matthew R and Huang, Weilin},
  booktitle={International Conference on Computer Vision (ICCV)},
  year={2021},
}

@inproceedings{zhang2021varifocalnet,
  title={Varifocalnet: An iou-aware dense object detector},
  author={Zhang, Haoyang and Wang, Ying and Dayoub, Feras and Sunderhauf, Niko},
  booktitle={Conference on Computer Vision and Pattern Recognition (CVPR)},
  year={2021}
}

@article{zhang2022dino,
  title={Dino: Detr with improved denoising anchor boxes for end-to-end object detection},
  author={Zhang, Hao and Li, Feng and Liu, Shilong and Zhang, Lei and Su, Hang and Zhu, Jun and Ni, Lionel M and Shum, Heung-Yeung},
  journal={arXiv preprint arXiv:2203.03605},
  year={2022}
}

@inproceedings{zong2023detrs,
  title={Detrs with collaborative hybrid assignments training},
  author={Zong, Zhuofan and Song, Guanglu and Liu, Yu},
  booktitle={International Conference on Computer Vision (ICCV)},
  year={2023}
}

@inproceedings{hendrycks2018benchmarking,
  title={Benchmarking Neural Network Robustness to Common Corruptions and Perturbations},
  author={Hendrycks, Dan and Dietterich, Thomas},
  booktitle={International Conference on Learning Representations (ICLR)},
  year={2019}
}

@article{michaelis2019benchmarking,
  title={Benchmarking robustness in object detection: Autonomous driving when winter is coming},
  author={Michaelis, Claudio and Mitzkus, Benjamin and Geirhos, Robert and Rusak, Evgenia and Bringmann, Oliver and Ecker, Alexander S and Bethge, Matthias and Brendel, Wieland},
  journal={arXiv preprint arXiv:1907.07484},
  year={2019}
}

@inproceedings{kuppers2020multivariate,
  title={Multivariate confidence calibration for object detection},
  author={Kuppers, Fabian and Kronenberger, Jan and Shantia, Amirhossein and Haselhoff, Anselm},
  booktitle={Conference on Computer Vision and Pattern Recognition Workshops (CVPRW)},
  year={2020}
}

@inproceedings{kuzucu2024calibration,
  title={On calibration of object detectors: Pitfalls, evaluation and baselines},
  author={Kuzucu, Selim and Oksuz, Kemal and Sadeghi, Jonathan and Dokania, Puneet K},
  booktitle={European Conference on Computer Vision (ECCV)},
  year={2024},
  organization={Springer}
}

@inproceedings{guo2017calibration,
  title={On calibration of modern neural networks},
  author={Guo, Chuan and Pleiss, Geoff and Sun, Yu and Weinberger, Kilian Q},
  booktitle={International Conference on Machine Learning (ICML)},
  year={2017},
}

@article{munir2023cal,
  title={Cal-DETR: calibrated detection transformer},
  author={Munir, Muhammad Akhtar and Khan, Salman H and Khan, Muhammad Haris and Ali, Mohsen and Shahbaz Khan, Fahad},
  journal={Advances in Neural Information Processing Systems (NeurIPS)},
  year={2023}
}

@inproceedings{munir2023bridging,
  title={Bridging precision and confidence: A train-time loss for calibrating object detection},
  author={Munir, Muhammad Akhtar and Khan, Muhammad Haris and Khan, Salman and Khan, Fahad Shahbaz},
  booktitle={Conference on Computer Vision and Pattern Recognition (CVPR)},
  year={2023}
}

@article{munir2022towards,
  title={Towards improving calibration in object detection under domain shift},
  author={Munir, Muhammad Akhtar and Khan, Muhammad Haris and Sarfraz, M and Ali, Mohsen},
  journal={Advances in Neural Information Processing Systems (NeurIPS)},
  year={2022}
}

@inproceedings{liu2022devil,
  title={The devil is in the margin: Margin-based label smoothing for network calibration},
  author={Liu, Bingyuan and Ben Ayed, Ismail and Galdran, Adrian and Dolz, Jose},
  booktitle={Conference on Computer Vision and Pattern Recognition (CVPR)},
  year={2022}
}

@inproceedings{hebbalaguppe2022stitch,
  title={A stitch in time saves nine: A train-time regularizing loss for improved neural network calibration},
  author={Hebbalaguppe, Ramya and Prakash, Jatin and Madan, Neelabh and Arora, Chetan},
  booktitle={Conference on Computer Vision and Pattern Recognition (CVPR)},
  year={2022}
}

@inproceedings{oksuz2023towards,
  title={Towards building self-aware object detectors via reliable uncertainty quantification and calibration},
  author={Oksuz, Kemal and Joy, Tom and Dokania, Puneet K},
  booktitle={Conference on Computer Vision and Pattern Recognition (CVPR)},
  year={2023}
}

@article{jiang2018trust,
  title={To trust or not to trust a classifier},
  author={Jiang, Heinrich and Kim, Been and Guan, Melody and Gupta, Maya},
  journal={Advances in Neural Information Processing Systems (NeurIPS)},
  year={2018}
}

@article{platt1999probabilistic,
  title={Probabilistic outputs for support vector machines and comparisons to regularized likelihood methods},
  author={Platt, John and others},
  journal={Advances in Large Margin Classifiers},
  year={1999},
}

@inproceedings{zadrozny2001learning,
  title={Learning and making decisions when costs and probabilities are both unknown},
  author={Zadrozny, Bianca and Elkan, Charles},
  booktitle={International Conference on Knowledge Discovery and Data Mining},
  year={2001}
}

@inproceedings{zadrozny2002transforming,
  title={Transforming classifier scores into accurate multiclass probability estimates},
  author={Zadrozny, Bianca and Elkan, Charles},
  booktitle={International Conference on Knowledge Discovery and Data Mining},
  year={2002}
}

@inproceedings{zhang2020mix,
  title={Mix-n-match: Ensemble and compositional methods for uncertainty calibration in deep learning},
  author={Zhang, Jize and Kailkhura, Bhavya and Han, T Yong-Jin},
  booktitle={International Conference on Machine Learning (ICML)},
  year={2020},
}

@inproceedings{tomani2022parameterized,
  title={Parameterized temperature scaling for boosting the expressive power in post-hoc uncertainty calibration},
  author={Tomani, Christian and Cremers, Daniel and Buettner, Florian},
  booktitle={European Conference on Computer Vision},
  year={2022},
}

@article{pereyra2017regularizing,
  title={Regularizing neural networks by penalizing confident output distributions},
  author={Pereyra, Gabriel and Tucker, George and Chorowski, Jan and Kaiser, {\L}ukasz and Hinton, Geoffrey},
  journal={arXiv preprint arXiv:1701.06548},
  year={2017}
}

@article{muller2019does,
  title={When does label smoothing help?},
  author={M{\"u}ller, Rafael and Kornblith, Simon and Hinton, Geoffrey E},
  journal={Advances in Neural Information Processing Systems (NeurIPS)},
  year={2019}
}

@inproceedings{pathiraja2023multiclass,
  title={Multiclass confidence and localization calibration for object detection},
  author={Pathiraja, Bimsara and Gunawardhana, Malitha and Khan, Muhammad Haris},
  booktitle={Conference on Computer Vision and Pattern Recognition (CVPR)},
  year={2023}
}

\clearpage
\setcounter{page}{1}

\title{Efficient Post-hoc Calibration in Object Detection without Held-Out Data}

\author{Supplementary Material}
\authorrunning{N. Ebert et al.}
\titlerunning{Post-hoc Calibration in Object Detection without Held-Out Data}
\institute{}

\maketitle
\appendix

\setcounter{figure}{6}
\setcounter{table}{4}

\section{Detailed Experimental Settings}
\label{sec:supp_imp_detail}

Our main evaluations are performed on COCO \cite{lin2014microsoft}, a large-scale dataset with 118k training and 5k validation images covering 80 classes. Following the standard protocol of Kuzucu et al. \cite{kuzucu2024calibration}, we split the COCO validation set into two equal parts: \textit{MiniVal}, which serves as a held-out calibration set for traditional post-hoc methods, and \textit{MiniTest}, which is used exclusively for evaluation. To assess robustness under domain shift, we additionally use COCO-C \cite{hendrycks2018benchmarking}, which introduces common corruptions to the \textit{MiniTest} images.

Beyond COCO, we also evaluate on Cityscapes \cite{cordts2016cityscapes}, consisting of 2,975 training and 500 validation images across 8 urban classes. As in the COCO setup, the validation split is further divided into \textit{MiniVal} and \textit{MiniTest}. For domain-shift evaluation, we employ Foggy Cityscapes \cite{SDHV18}, which applies synthetic fog to the \textit{MiniTest} set, as well as the 10k-image validation set of BDD100K \cite{yu2020bdd100k}. To adapt BDD100K to the Cityscapes setting, we map classes between the two datasets and also construct a small OD calibration set (\textit{MiniTrain}) by sampling 1k images from the BDD100K training set.

Finally, we investigate extremely data-scarce settings using two small medical datasets: AGAR-Vague \cite{majchrowska2025assessing}, which contains 640 training and 210 validation images across five bacterial classes, and BCCD \cite{BCCD2019}, a blood cell dataset with 328 training images, 73 validation images (used as held-out set), and 36 test images. In the case of AGAR, a subset of 150 images of the training set is used as held-out calibration set for traditional post-hoc methods. Our method, in contrast, can leverage the entire training set for calibrator optimization.

In all our evaluations, we employ Platt Scaling (PS) and Isotonic Regression (IR) as post-hoc calibrators. Following prior work \cite{kuzucu2024calibration,munir2023cal,munir2023bridging}, we report D-ECE and LaECE using an IoU threshold of $\tau=0.50$ and a fixed confidence threshold of $0.30$. This threshold helps mitigate bias in calibrator training by filtering out large numbers of low-confidence predictions (\(\hat{z} < 0.30\)), which could otherwise dominate the calibration process. To follow the standard practice \cite{kuzucu2024calibration}, we use 10 bins to compute both D-ECE and LaECE. 

\section{Further Studies on COCO}\label{sec:supp_sota}

\subsection{LRP-based Thresholding}

\begin{table*}[t]
\centering
\caption{Comparison of state-of-the-art calibration methods applied to Deformable DETR \cite{zhu2021deformable}, evaluated on COCO (ID) and COCO-C (OD). Metrics include calibration errors (D-ECE, LaECE, LaACE; lower is better) and detection accuracy (AP; higher is better, and LRP; lower is better). Calibration was performed using model-dependent confidence thresholds based on LRP \cite{kuzucu2024calibration, oksuz2021one}. Bold indicates the best result, underlined denotes the second best.}
\label{tab:sota_lrp_thresh}
\resizebox{\linewidth}{!}{
\begin{tabular}{llcccccccccc}
\toprule
\multirow{2}{*}{\textbf{Cal. Type}} &  \multirow{2}{*}{\textbf{Method}} &\multicolumn{5}{c}{\textbf{In-Domain (COCO \cite{lin2014microsoft})}} & \multicolumn{5}{c}{\textbf{Out-Domain (COCO-C \cite{hendrycks2018benchmarking,lin2014microsoft})}} \\ \cmidrule(lr){3-7} \cmidrule(lr){8-12}
&  & \textbf{D-ECE} & \textbf{LaECE} & \textbf{LaACE} & \textbf{AP} & \textbf{LRP} & \textbf{D-ECE} & \textbf{LaECE} & \textbf{LaACE} & \textbf{AP} & \textbf{LRP} \\
\midrule
\multirow{1}{*}{Uncal.} & - & 14.9 & 12.2 & 28.7 & 44.2 & 66.3 & 14.1 & 17.7 & 31.6 & 22.3 & 84.0 \\
\midrule
\multirow{5}{*}{\shortstack[l]{Train- \\ Time}}
& MbLS \cite{liu2022devil} & 18.5 & 16.0 & 32.2 &  44.3 & 66.5 & 17.4 & 19.2 & 33.8 & 20.7 & 85.3 \\
& MDCA \cite{hebbalaguppe2022stitch} & 14.6 & 12.3 & 28.6 & 43.8 & 66.9 & 14.4 & 18.2 & 32.1 & 20.6& 85.4 \\
& TCD \cite{munir2022towards} & 14.5 & 12.0 & 28.5 & 44.0 & 67.0 & 14.5 & 18.2 & 32.0 & 20.8 & 85.2 \\
& BPC \cite{munir2023bridging} & 11.7 & 11.8 & 26.6 & 43.6 & 67.3 & 11.7 & 18.3  & 30.6 & 20.6 & 85.4 \\
& Cal-DETR \cite{munir2023cal} & 9.4 & 11.5 & 26.5 & 44.4 & 66.2 & 9.3 & 17.9 & 30.6 & 21.4 & 84.3 \\
\midrule
\multirow{4}{*}{\shortstack[l]{Post-hoc \\ w/ held-out \\ cal. set \cite{kuzucu2024calibration}}}
& PS (D-ECE) & 2.4 & 15.8 & 25.7 & 44.2 & 66.3 & 6.1 & 22.2 & 30.6 & 22.3 & 83.9 \\
& PS (LaECE) & 9.4 & 10.1 & 25.7 & 44.2 & 66.3 & 8.2 & 17.2 & 29.5 & 22.3 & 83.9 \\
& IR (D-ECE) & 2.6 & 15.3 & 25.9 & 43.7 & 66.3 & 6.1 & 20.5 & 31.1 & 22.3 & 84.0 \\
& IR (LaECE) & 9.3 & \textbf{8.4} & 25.1 & 43.7 & 66.3 & 7.9 & \textbf{14.9} & \underline{29.3} & 22.3 & 84.0 \\
\midrule
\multirow{4}{*}{\shortstack[l]{Post-hoc \\ w/o held-out \\ cal. set (ours)}}
& PS (D-ECE) & \textbf{1.1} & 15.6 & 25.2 & 44.2 & 66.3 & \textbf{4.5} & 22.4 & 30.3 & 22.3 & 83.9 \\
& PS (LaECE) & 9.3 & 10.0 & \underline{25.0} & 44.2 & 66.3 & 7.8 & 17.7 & 29.4 & 22.3 & 83.9 \\
& IR (D-ECE) & \underline{1.2} & 15.3 & 25.3 & 43.7 & 66.3 & \underline{4.9} & 20.7 & 30.6 & 22.3 & 84.0 \\
& IR (LaECE) & 8.6 & \underline{9.5} & \textbf{24.4} & 43.7 & 66.3 & 8.2 & \underline{15.4} & \textbf{29.1} & 22.3 & 84.0 \\
\bottomrule
\end{tabular}}
\end{table*}

In our primary COCO experiment (Section \ref{sec:sota_coco}), we conduct a detailed evaluation and comparison against state-of-the-art train-time calibration methods \cite{munir2023cal,munir2023bridging,munir2022towards,pathiraja2023multiclass,liu2022devil,hebbalaguppe2022stitch} and post-hoc calibration approaches \cite{kuzucu2024calibration}. In this setup, we initially followed the established practice of applying a fixed confidence threshold of $0.30$ across all classes to remove low-confidence detections that would otherwise negatively affect calibration. However, Kuzucu et al. \cite{kuzucu2024calibration} proposed class-specific, model-dependent thresholds derived from the Localization-Recall-Precision Error (LRP) \cite{oksuz2021one}. LRP is an accuracy metric (lower is better) designed as an alternative to AP, combining True Positives (TP), False Positives (FP), False Negatives (FN), and localization error into a single measure. In contrast to AP, LRP penalizes detectors with poor recall or precision much more strongly, making it sensitive to the chosen detection threshold and preventing the artificial promotion of certain models when fixed thresholds are used \cite{kuzucu2024calibration}.

Table \ref{tab:sota_lrp_thresh} reports our results using these model-dependent LRP thresholds for both COCO (ID) and COCO-C (OD), evaluated on Deformable DETR (D-DETR) \cite{zhu2021deformable} with a ResNet-50 backbone. We present calibration performance (D-ECE, LaECE, LaACE) alongside with our standard detection metric (AP) and the LRP. For this experiment, our calibrators are trained on a 5k subset of the training data (\textit{MiniTrain}) and employ a stricter IoU threshold of $\tau=0.60$ during calibrator training.

\begin{figure*}[p]
  \centering
  \begin{subfigure}[b]{0.45\textwidth}
  \centering
  \includegraphics[width=\linewidth]{images/rd_uncal.png}
  \caption{D-DETR (Uncal.) \cite{zhu2021deformable}}
  \end{subfigure}
  \hfill
  \begin{subfigure}[b]{0.45\textwidth}
  \centering
  \includegraphics[width=\linewidth]{images/rd_ddetr_tcd.png}
  \caption{D-DETR + TCD \cite{munir2022towards}}
  \end{subfigure}
  \hfill
  \begin{subfigure}[b]{0.45\textwidth}
  \centering
  \includegraphics[width=\linewidth]{images/rd_bpc.png}
  \caption{D-DETR + BPC \cite{munir2023bridging}}
  \end{subfigure}
  \hfill
  \begin{subfigure}[b]{0.45\textwidth}
  \centering
  \includegraphics[width=\linewidth]{images/rd_caldetr.png}
  \caption{Cal-DETR \cite{munir2023cal}}
  \end{subfigure}
  \hfill
  \begin{subfigure}[b]{0.45\textwidth}
  \centering
  \includegraphics[width=\linewidth]{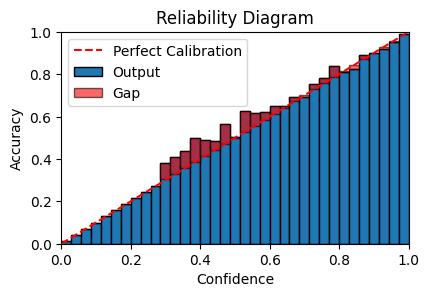}
  \caption{D-DETR + PS \cite{kuzucu2024calibration}}
  \end{subfigure}
  \hfill
  \begin{subfigure}[b]{0.45\textwidth}
  \centering
  \includegraphics[width=\linewidth]{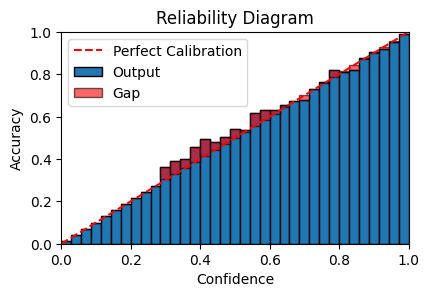}
  \caption{D-DETR + PS (Ours)}
  \end{subfigure}
  \hfill
  \begin{subfigure}[b]{0.45\textwidth}
  \centering
  \includegraphics[width=\linewidth]{images/rd_ir.png}
  \caption{D-DETR + IR \cite{kuzucu2024calibration}}
  \end{subfigure}
  \hfill
  \begin{subfigure}[b]{0.45\textwidth}
  \centering
  \includegraphics[width=\linewidth]{images/rd_ours.png}
  \caption{D-DETR + IR (Ours)}
  \end{subfigure}
  \caption{Reliability Diagrams of Deformable DETER \cite{zhu2021deformable} on COCO \cite{lin2014microsoft} visualizing the calibration error (gap) and a perfect detection calibration.}
  \label{fig:RD}
\end{figure*}

The results in Table~\ref{tab:sota_lrp_thresh} show a similar trend to those in Table~\ref{tab:sota}, further demonstrating the effectiveness of our approach. Without requiring a separate held-out calibration set, our method consistently outperforms existing train-time calibration techniques and achieves comparable or superior performance relative to traditional post-hoc calibration methods that rely on held-out data. Notably, our approach attains the lowest D-ECE scores in both in-domain and out-of-domain settings, indicating improved calibration quality. Additionally, detection accuracy (AP and LRP) remains competitive, confirming that calibration gains are not achieved at the expense of model performance. These results highlight that careful recalibration using training data alone, combined with a stricter IoU threshold during calibrator training, can yield reliable and robust calibration without the need for extra validation data, making our method especially valuable in scenarios where annotated calibration sets are scarce or unavailable.

\subsection{Reliability Diagrams}

The reliability diagrams in Figure \ref{fig:RD} compare the calibration performance of different variants of Deformable DETR on COCO. The uncalibrated model (a) exhibits clear miscalibration, with predicted accuracies exceeding actual confidences across most bins. Existing calibration methods such as TCD \cite{munir2022towards} (b), BPC \cite{munir2023bridging} (c), and Cal-DETR \cite{munir2023cal} (d) reduce some gaps but still show noticeable deviations from the ideal diagonal, particularly in low-confidence regions. Post-hoc strategies like PS \cite{kuzucu2024calibration} (e) also improve alignment but leave residual inconsistencies. In contrast, our proposed train-data post-hoc calibration methods (f) and (h) yield substantially tighter conformity between confidence and accuracy, reflected in smaller gaps and curves that closely follow the perfect calibration line. These results demonstrate that our approaches achieve more reliable confidence estimates and better overall detection calibration.

\subsection{Calibration of Different Detection Methods}

\begin{table}[t]
\centering
\caption{Comparison of post-hoc calibration methods in terms of calibration quality (D-ECE, LaECE; lower is better) and detection accuracy (AP, AP\textsuperscript{50}; higher is better) on COCO \cite{lin2014microsoft} (ID), and COCO-C \cite{hendrycks2018benchmarking} (OD). Evaluations are performed using five different object detection models \cite{feng2021tood,zhang2021varifocalnet,zong2023detrs,zhang2022dino,Ren_2017} (trained on COCO) and a fixed  IoU-threshold ($\tau = 0.5$) for evaluation.}
\label{tab:coco_models}
\resizebox{\linewidth}{!}{
\begin{tabular}{lclccccccccccc}
\hline
\multirow{2}{*}{\textbf{Detector}} & \multirow{2}{*}{\textbf{Backbone}} & \multirow{2}{*}{\textbf{Cali.-Set}} & \multicolumn{3}{c}{\textbf{Uncalibrated}} & \multicolumn{3}{c}{\textbf{Platt Scaling}} & \multicolumn{3}{c}{\textbf{Isotonic Regression}} & \multicolumn{2}{c}{\textbf{Acc.}} \\ \cmidrule(lr){4-6} \cmidrule(lr){7-9} \cmidrule(lr){10-12} \cmidrule(lr){13-14}
 & & & \textbf{D-ECE} & \textbf{LaECE} & \textbf{LaACE} & \textbf{D-ECE} & \textbf{LaECE} & \textbf{LaACE} & \textbf{D-ECE} & \textbf{LaECE} & \textbf{LaACE} & \textbf{AP}  & \textbf{AP\textsuperscript{50}}  \\ 
 \midrule
\multicolumn{14}{c}{\textit{D-ECE Optimized}} \\
\midrule
\multirow{2}{*}{Faster R-CNN \cite{Ren_2017}} & \multirow{2}{*}{ResNet50 \cite{he2016deep}} & MiniVal  & \multirow{2}{*}{16.7} & \multirow{2}{*}{28.3} & \multirow{2}{*}{35.2} & 0.4 & 16.8 & 28.4 & 1.0 & 15.9 & 28.8 & \multirow{2}{*}{37.5} & \multirow{2}{*}{57.5} \\
& & MiniTrain  & & & & 0.9 & 17.0 & 28.3 & 1.0 & 16.1 & 28.3 & & \\ \hline

\multirow{2}{*}{TOOD \cite{feng2021tood}} & \multirow{2}{*}{ResNet50 \cite{he2016deep}} & MiniVal  & \multirow{2}{*}{11.7} & \multirow{2}{*}{14.0} & \multirow{2}{*}{31.6} & 0.7 & 16.9 & 28.8 & 1.1 & 16.4 & 29.0 & \multirow{2}{*}{44.5} & \multirow{2}{*}{61.8} \\
& & MiniTrain  & & & & 1.4 & 16.5 & 28.1 & 1.4 & 16.5 & 28.2 & & \\ \hline

\multirow{2}{*}{VariFocalNet \cite{zhang2021varifocalnet}} & \multirow{2}{*}{ResNet50 \cite{he2016deep}} & MiniVal  & \multirow{2}{*}{11.0} & \multirow{2}{*}{17.5} & \multirow{2}{*}{30.0} & 0.6 & 15.4 & 26.2 & 1.1 & 15.4 & 26.1 & \multirow{2}{*}{48.2} & \multirow{2}{*}{66.2} \\
& & MiniTrain & & & & 1.8 & 15.8 & 25.6 & 1.6 & 15.5 & 25.8 & & \\ \hline

\multirow{4}{*}{DINO \cite{zhang2022dino}} & \multirow{2}{*}{ResNet50 \cite{he2016deep}} & MiniVal  & \multirow{2}{*}{15.0} & \multirow{2}{*}{12.6} & \multirow{2}{*}{30.6} & 1.2 & 14.8  & 27.3  & 0.8 & 15.2  & 26.4  & \multirow{2}{*}{49.3} & \multirow{2}{*}{66.4} \\
& & MiniTrain  & & & & 0.9 & 15.0  & 27.2  & 0.7 & 15.1  & 26.9  & & \\ \cline{2-14} 

& \multirow{2}{*}{Swin-L \cite{liu2021swin}} & MiniVal  & \multirow{2}{*}{11.3} & \multirow{2}{*}{10.7} & \multirow{2}{*}{26.0} & 1.7 & 14.5 & 25.0 & 0.6 & 13.5 & 23.9 & \multirow{2}{*}{59.0} & \multirow{2}{*}{77.7} \\
& & MiniTrain  & & & & 1.3 & 14.6 & 24.7 & 1.5 & 14.7 & 23.7 & & \\ \hline

\multirow{4}{*}{Co-DINO \cite{zong2023detrs}} & \multirow{2}{*}{ResNet50 \cite{he2016deep}} & MiniVal  & \multirow{2}{*}{13.9} & \multirow{2}{*}{13.5} & \multirow{2}{*}{31.5} & 1.0 &  15.2 & 27.0 & 0.9 & 15.1 & 26.7 & \multirow{2}{*}{52.2} & \multirow{2}{*}{68.9} \\
& & MiniTrain  & & & & 0.7 & 15.6 & 26.7 & 1.0 & 15.3 & 26.3 & & \\ \cline{2-14} 

& \multirow{2}{*}{Swin-L \cite{liu2021swin}} & MiniVal  & \multirow{2}{*}{12.9} & \multirow{2}{*}{12.3} & \multirow{2}{*}{28.0} & 1.0 & 13.5 & 23.7 & 0.7 & 13.2 & 23.3 & \multirow{2}{*}{64.4} & \multirow{2}{*}{81.6} \\
& & MiniTrain  & & & & 0.9 & 13.4 & 23.5 & 0.4 & 13.0 & 23.0 & & \\ 

\midrule
\multicolumn{14}{c}{\textit{LaECE Optimized}} \\
\midrule

\multirow{2}{*}{Faster R-CNN \cite{Ren_2017}} & \multirow{2}{*}{ResNet50 \cite{he2016deep}} & MiniVal  & \multirow{2}{*}{16.7} & \multirow{2}{*}{28.3} & \multirow{2}{*}{35.2} & 13.9 & 12.6 & 27.0 & 11.1 & 9.4  & 26.4 & \multirow{2}{*}{37.5} & \multirow{2}{*}{57.5} \\
& & MiniTrain  & & & & 12.5 & 11.7 & 26.4 & 10.3 & 8.9 & 25.9 & & \\ \hline

\multirow{2}{*}{TOOD \cite{feng2021tood}} & \multirow{2}{*}{ResNet50 \cite{he2016deep}} & MiniVal  & \multirow{2}{*}{11.7} & \multirow{2}{*}{14.0} & \multirow{2}{*}{31.6} & 11.1 & 11.9 & 27.2 & 9.0 & 10.0 & 26.8 & \multirow{2}{*}{44.5} & \multirow{2}{*}{61.8} \\
& & MiniTrain  & & & & 10.5 & 12.6 & 27.1 & 8.5 & 10.8 & 26.2 & & \\ \hline

\multirow{2}{*}{VariFocalNet \cite{zhang2021varifocalnet}} & \multirow{2}{*}{ResNet50 \cite{he2016deep}} & MiniVal  & \multirow{2}{*}{11.0} & \multirow{2}{*}{17.5} & \multirow{2}{*}{30.0} & 12.1 & 11.4 & 25.5  & 9.1 & 8.7 & 25.4 & \multirow{2}{*}{48.2} & \multirow{2}{*}{66.2} \\
& & MiniTrain  & & & & 9.8 & 12.0 & 24.3 & 7.5 & 9.4 & 24.2 & & \\ \hline

\multirow{4}{*}{DINO \cite{zhang2022dino}} & \multirow{2}{*}{ResNet50 \cite{he2016deep}} & MiniVal  & \multirow{2}{*}{15.0} & \multirow{2}{*}{12.6} & \multirow{2}{*}{30.6} & 10.1 & 11.9  & 27.3  & 9.2 & 8.5  & 25.6 & \multirow{2}{*}{49.3} & \multirow{2}{*}{66.4} \\
& & MiniTrain  & & & & 8.8 & 11.5  & 27.1  & 8.4 & 8.8  & 25.3 & & \\ \cline{2-14} 

& \multirow{2}{*}{Swin-L \cite{liu2021swin}} & MiniVal  & \multirow{2}{*}{11.3} & \multirow{2}{*}{10.7} & \multirow{2}{*}{26.0} & 9.3 & 10.3 & 24.5 & 8.7 & 7.4 & 22.7 & \multirow{2}{*}{59.0} & \multirow{2}{*}{77.7} \\
& & MiniTrain  & & & & 7.3 & 10.7 & 24.0 & 6.3 & 8.6  & 22.0 & & \\ \hline 

\multirow{4}{*}{Co-DINO \cite{zong2023detrs}} & \multirow{2}{*}{ResNet50 \cite{he2016deep}} & MiniVal  & \multirow{2}{*}{13.9} & \multirow{2}{*}{13.5} & \multirow{2}{*}{31.5} & 9.8 &  12.0 & 26.6 & 8.4 & 9.5 & 25.5 & \multirow{2}{*}{52.2} & \multirow{2}{*}{68.9} \\
& & MiniTrain  & & & & 9.6 & 11.2 & 26.2 & 7.8 & 8.8 & 25.0 & & \\ \cline{2-14} 

& \multirow{2}{*}{Swin-L \cite{liu2021swin}} & MiniVal  & \multirow{2}{*}{12.9} & \multirow{2}{*}{12.3} & \multirow{2}{*}{28.0} & 9.2 & 9.7 & 23.3 & 7.7 & 7.2 & 21.6 & \multirow{2}{*}{64.4} & \multirow{2}{*}{81.6} \\
& & MiniTrain  & & & & 8.6 & 9.9 & 22.8 & 7.1 & 7.1 & 22.1 & & \\ 
\bottomrule
\end{tabular}}
\end{table}

Table \ref{tab:coco_models} presents a comprehensive comparison of calibration performance and detection accuracy across a diverse range of object detectors. This includes classical CNN-based models employing Non-Maximum Suppression (NMS) \cite{Ren_2017, feng2021tood, zhang2021varifocalnet} as well as state-of-the-art DETR-like architectures \cite{zhang2022dino, zong2023detrs}. Our proposed IR- and PS-based post-hoc calibration methods are trained on the \textit{MiniTrain} subset using a model-specific, stricter IoU criterion, which differs from the fixed IoU threshold of $\tau=0.5$ used during evaluation for all models. Additionally, we benchmark our approach against the traditional strategy that relies on a separate held-out calibration set (COCO \textit{MiniVal}).

The results in Table \ref{tab:coco_models} shows that our method consistently improves calibration quality compared to uncalibrated baselines and mostly outperforms traditional post-hoc calibration techniques that rely on a held-out \textit{MiniVal} calibration set. Our approach demonstrates particularly strong performance with modern transformer-based detectors, which also achieve the highest accuracy values. In the case of classical CNN-based methods, our calibration results are slightly behind the traditional approach; however, we still achieve substantially better calibration than the uncalibrated baseline, highlighting the effectiveness of our method across different architectures.

Importantly, this evaluation demonstrates that our calibration strategy effectively generalizes to a variety of detection frameworks, bridging the gap between classical CNN-based detectors and recent transformer-based models. By leveraging (parts of) the training data for calibration and adapting the IoU threshold per model, our approach avoids the need for a dedicated held-out calibration set, making it both practical and efficient. Overall, these results in combination with Table \ref{tab:cityscapes-foggy-bdd} highlight the robustness and applicability of our method in achieving reliable and accurate object detection across diverse architectures and datasets.

\section{Further Studies on Cityscapes}\label{sec:supp_iou_ablation}

\begin{figure}[t!]
  \centering
  \begin{subfigure}[b]{0.45\textwidth}
  \centering
  \includegraphics[width=\linewidth]{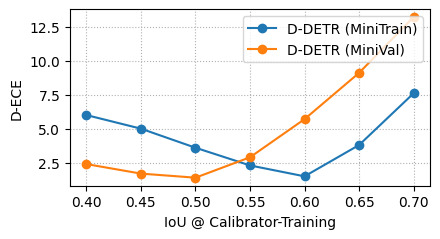}
  \caption{D-ECE for PS of D-DETR}
  \end{subfigure}
  \hfill
  \begin{subfigure}[b]{0.45\textwidth}
  \centering
  \includegraphics[width=\linewidth]{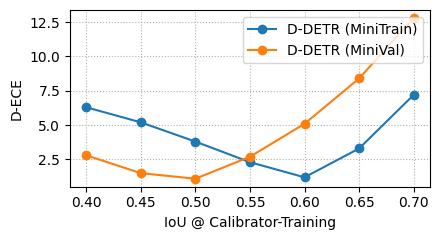}
  \caption{D-ECE for IR of D-DETR}
  \end{subfigure}
  \\
  \begin{subfigure}[b]{0.45\textwidth}
  \centering
  \includegraphics[width=\linewidth]{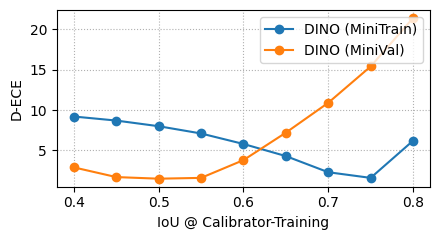}
  \caption{D-ECE for PS of DINO}
  \end{subfigure}
  \hfill
  \begin{subfigure}[b]{0.45\textwidth}
  \centering
  \includegraphics[width=\linewidth]{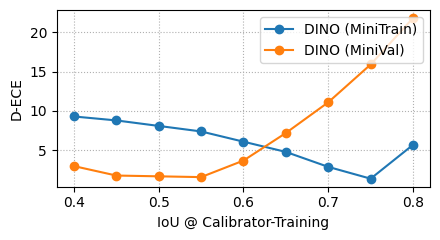}
  \caption{D-ECE for IR of DINO}
  \end{subfigure}
  \\
  \begin{subfigure}[b]{0.45\textwidth}
  \centering
  \includegraphics[width=\linewidth]{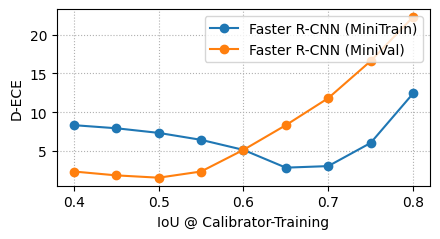}
  \caption{D-ECE for PS of Faster R-CNN}
  \end{subfigure}
  \hfill
  \begin{subfigure}[b]{0.45\textwidth}
  \centering
  \includegraphics[width=\linewidth]{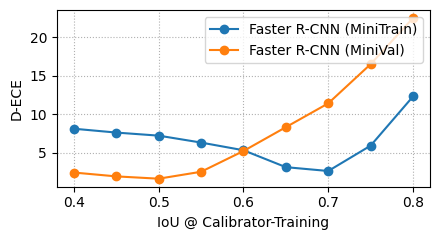}
  \caption{D-ECE for IR of Faster R-CNN}
  \end{subfigure}
  \caption{Search for the optimal confidence threshold $\tau$ for training the post-hoc calibrator for D-DETR \cite{zhu2021deformable}, DINO \cite{zhang2022dino} and Faster R-CNN \cite{Ren_2017}. We trained the calibrators on Cityscapes \cite{cordts2016cityscapes} \textit{MiniVal} (baseline) and \textit{Train} (ours) and evaluate on Cityscapes \textit{MiniTest}.}  
  \label{fig:comparison_iou_cs}
\end{figure}

In Figure \ref{fig:comparison_iou_cs}, we present a further ablation study for the Cityscapes dataset \cite{cordts2016cityscapes}. In this study, we investigate the optimal IoU threshold $\tau$ for training the post-hoc calibrator. Similar to our COCO analysis in the main-paper (Section \ref{sec:ablation}), tightening the true positive definition aims to mitigate overconfidence on familiar training samples. To this end, we conduct a calibration sensitivity analysis across three different object detection models: D-DETR \cite{zhu2021deformable}, DINO \cite{zhang2022dino}, and Faster R-CNN \cite{Ren_2017}. We trained the calibrators on Cityscapes $\textit{MiniVal}$ (baseline \cite{kuzucu2024calibration}) and $\textit{Train}$ (ours) and evaluated the D-ECE on the Cityscapes $\textit{MiniTest}$ set.

The results in Figure \ref{fig:comparison_iou_cs} consistently show that training the calibrator on a subset of the \textit{Train} data achieves D-ECE values comparable to those obtained using the held-out \textit{MiniVal} set across all models and metrics. Crucially, this approach enables calibrator training without relying on a separate, potentially unavailable validation set, thereby eliminating the need for an additional clean calibration split.

A key finding across all evaluated models (D-DETR, DINO, and Faster R-CNN), similar to Figure \ref{fig:comparison_iou}, is a consistent shift in the optimal IoU threshold. While the \textit{MiniVal} baseline performs best at $\tau = 0.50$, the optimal threshold for our \textit{Train}-based calibration shifts uniformly towards a stricter criterion. This adjustment effectively compensates for the model’s inherent overconfidence when calibrated on data it has seen during training. Overall, this behavior validates the use of a \textit{Train} subset for calibration as a robust strategy that delivers competitive performance without requiring a separate held-out validation set.
\end{document}